\pdfoutput=1
\documentclass[conference,letterpaper]{IEEEtran}
\IEEEoverridecommandlockouts

\usepackage{cite}
\usepackage{amsmath,amssymb,amsfonts}
\usepackage{graphicx}
\usepackage{booktabs}
\usepackage{amsthm}
\usepackage{algorithm}
\usepackage{algpseudocode}
\usepackage{bm}
\usepackage{xcolor}
\usepackage{enumitem}
\usepackage[normalem]{ulem}
\usepackage[caption=false,font=footnotesize]{subfig}
\usepackage{multirow}
\usepackage[hidelinks]{hyperref}
\usepackage{placeins}
\hypersetup{
    hidelinks,
    pdftitle={Cross-View Predictive Uncertainty Alignment for Bird's-Eye-View Segmentation from Multi-Camera Images},
    pdfauthor={Tianhao Wang, Kangshuo Li, Ali Riahi Samani, Leo Dai, and Feng Chen},
    pdfkeywords={bird's-eye view, uncertainty quantification, out-of-distribution detection, autonomous vehicles, semantic segmentation}
}

\newcommand{\feng}[1]{{\color{black} #1}}

\newtheorem{theorem}{Theorem}

\newtheorem{proposition}{Proposition}

\def\highlightresult#1{\colorbox[rgb]{0.812,0.886,0.953}{\textbf{#1}}}

\usepackage{eso-pic}
\newcommand{\arxivnotice}{%
    This paper has been accepted as a regular paper at the 2026 IEEE International Conference on Big Data (IEEE BigData 2026).
    \copyright~2026 IEEE. Personal use of this material is permitted. Permission from IEEE must be obtained for all other uses, in any current or future media, including reprinting/republishing this material for advertising or promotional purposes, creating new collective works, for resale or redistribution to servers or lists, or reuse of any copyrighted component of this work in other works.}
\AddToShipoutPictureBG*{%
    \AtPageLowerLeft{%
        \put(\LenToUnit{0.5\paperwidth},\LenToUnit{0.36in}){%
            \makebox[0pt][c]{\parbox[b]{\textwidth}{\footnotesize\arxivnotice}}}}}

\begin{document}

\title{Cross-View Predictive Uncertainty Alignment for Bird's-Eye-View Segmentation from Multi-Camera Images}

\author{\IEEEauthorblockN{Tianhao Wang\IEEEauthorrefmark{1},
Kangshuo Li\IEEEauthorrefmark{1}, Ali Riahi Samani\IEEEauthorrefmark{1},
Leo Dai\IEEEauthorrefmark{2}, and Feng Chen\IEEEauthorrefmark{1}}
\IEEEauthorblockA{\IEEEauthorrefmark{1}The University of Texas at Dallas,
Richardson, Texas, USA}
\IEEEauthorblockA{\IEEEauthorrefmark{2}University of California, Berkeley,
Berkeley, California, USA}}

\maketitle

\begin{abstract}

Bird's-eye-view semantic segmentation (BEVSS) from multi-camera images supports autonomous-vehicle planning and control. Reliable BEVSS requires accurate segmentation and calibrated uncertainty estimates under distribution shifts. Existing uncertainty quantification (UQ) approaches, including dropout and deep ensembles, estimate uncertainty directly in the BEV output space. They do not account for errors and information loss during multi-camera aggregation and projection. Consequently, uncertainty estimates for out-of-distribution (OOD) objects may become miscalibrated. We propose cross-view uncertainty alignment (CVUA), which models and transfers uncertainty during the camera-to-BEV transformation. CVUA quantifies predictive uncertainty in the camera view, where geometric and spatial structures are better preserved. It maps and aligns this uncertainty in BEV space through geometry-aware mapping. To mitigate mapping artifacts, we use a top-$k$ uncertainty regularization loss that selectively aligns BEV uncertainty within mapped high-uncertainty regions. Training uses data that contain pseudo OOD samples. CVUA does not use OOD labels during training. We evaluate on true OOD classes that differ from the pseudo OOD classes used during training. CVUA is architecture-agnostic. We evaluate it on CARLA and NuScenes with Lift-Splat-Shoot (LSS), Cross-View Transformer (CVT), CycleBEV, SimpleBEV, and GaussianLSS. CVUA consistently improves OOD detection. Compared with the strongest non-CVUA result in each setting, the gains reach 0.15 in area under the precision-recall curve (AUPR) and 0.19 in area under the receiver operating characteristic curve (AUROC) while maintaining comparable segmentation accuracy.

\end{abstract}


\section{Introduction}
\feng{Camera-only bird's-eye-view semantic segmentation (BEVSS) transforms multi-camera images into a unified top-down semantic map for autonomous-driving perception~\cite{Philion2020LiftSS,zhou2022cross,harley2023simple}. 
The camera-to-BEV transformation introduces depth ambiguity, geometric distortion, occlusion, and information loss; recent approaches such as GaussianLSS explicitly model uncertainty arising from depth-based view transformation~\cite{Lu_2025_CVPR}. 
Reliable BEVSS therefore requires both accurate segmentation and uncertainty estimates that reflect these transformation effects, particularly under distribution shift.}

\feng{A key difficulty is that uncertainty can arise before the final BEV prediction is formed. 
Errors in depth estimation, cross-view aggregation, occlusion, and geometric projection may distort or discard information during the camera-to-BEV transformation. 
Consequently, uncertainty estimated only in the BEV output may not faithfully reflect uncertainty already present in the camera views. 
This motivates explicitly transferring and aligning uncertainty across the two representations.}

\begin{figure*}[ht]
    \centering
    \subfloat[CARLA]{%
    \begin{minipage}[b]{\textwidth}
        \begin{tabular}{@{}c@{}c@{}c@{}c@{}c@{}c@{}}
            \tiny\textbf{Camera Input} &
            \tiny\textbf{GT OOD} &
            \tiny\textbf{CVUA (ours)} &
            \tiny\textbf{EDL-UFCE} &
            \tiny\textbf{EDL} &
            \tiny\textbf{Energy} \\
            \raisebox{-0.1\height}{%
            \begin{minipage}[c]{0.30\linewidth}
                \centering
                \setlength{\tabcolsep}{0pt}%
                \renewcommand{\arraystretch}{0}%
                \begin{tabular}{@{}ccc@{}}
                    \includegraphics[width=\dimexpr\linewidth/3\relax]{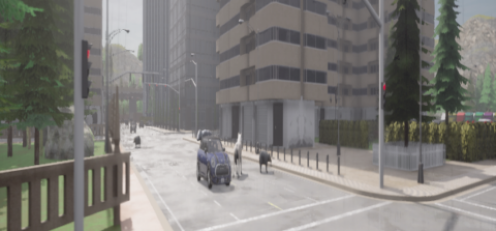} &
                    \includegraphics[width=\dimexpr\linewidth/3\relax]{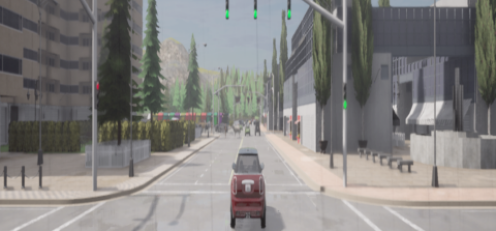} &
                    \includegraphics[width=\dimexpr\linewidth/3\relax]{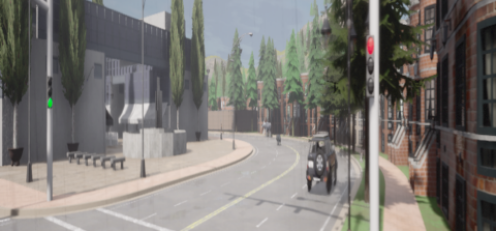} \\
                    \includegraphics[width=\dimexpr\linewidth/3\relax]{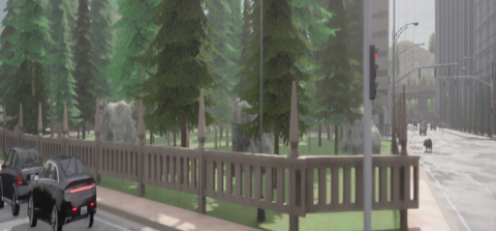} &
                    \includegraphics[width=\dimexpr\linewidth/3\relax]{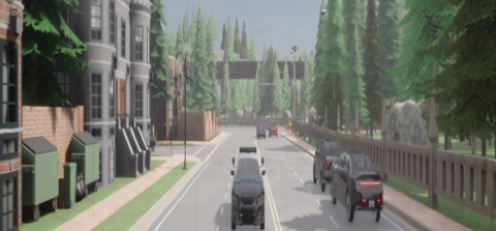} &
                    \includegraphics[width=\dimexpr\linewidth/3\relax]{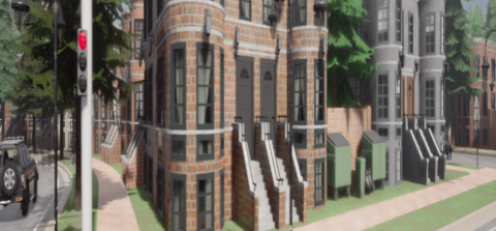} \\
                \end{tabular}
                \text{(Carla)}
            \end{minipage}} &
            \raisebox{-0.5\height}{\includegraphics[width=0.14\linewidth]{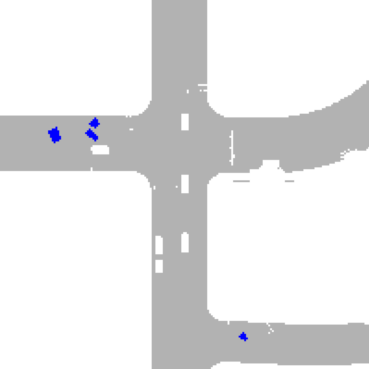}} &
            \raisebox{-0.5\height}{\includegraphics[width=0.14\linewidth]{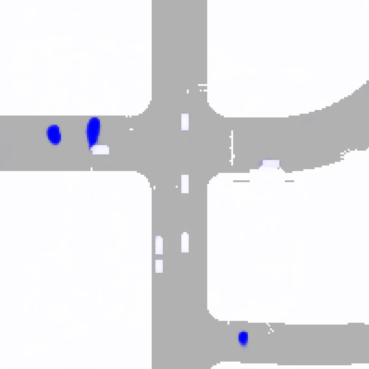}} &
            \raisebox{-0.5\height}{\includegraphics[width=0.14\linewidth]{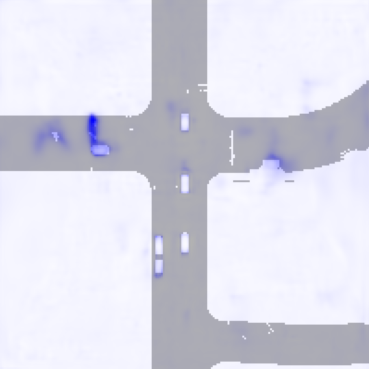}} &
            \raisebox{-0.5\height}{\includegraphics[width=0.14\linewidth]{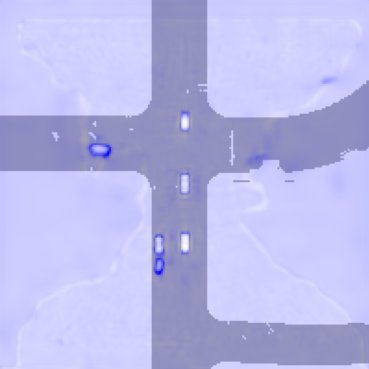}} &
            \raisebox{-0.5\height}{\includegraphics[width=0.14\linewidth]{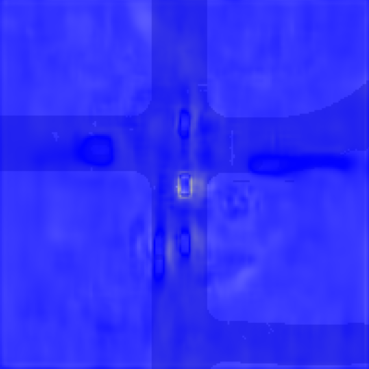}} \\
            \raisebox{-0.1\height}{%
            \begin{minipage}[c]{0.30\linewidth}
                \centering
                \setlength{\tabcolsep}{0pt}%
                \renewcommand{\arraystretch}{0}%
                \begin{tabular}{@{}ccc@{}}
                    \includegraphics[width=\dimexpr\linewidth/3\relax]{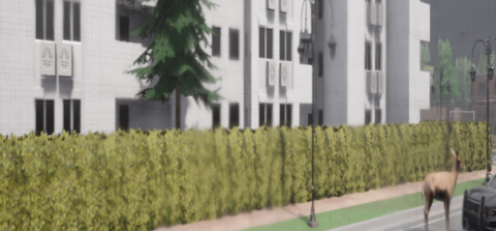} &
                    \includegraphics[width=\dimexpr\linewidth/3\relax]{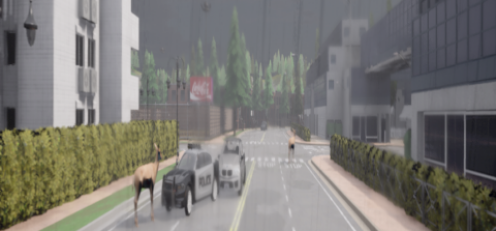} &
                    \includegraphics[width=\dimexpr\linewidth/3\relax]{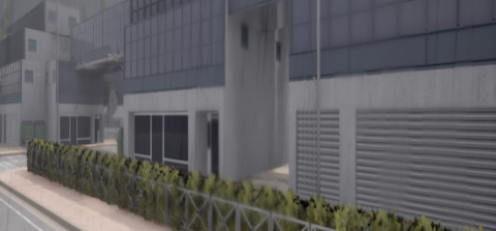} \\
                    \includegraphics[width=\dimexpr\linewidth/3\relax]{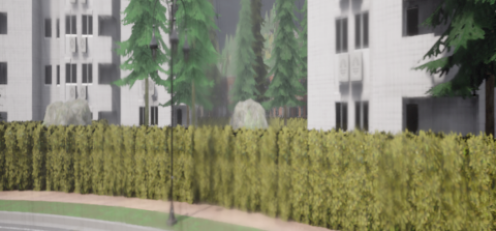} &
                    \includegraphics[width=\dimexpr\linewidth/3\relax]{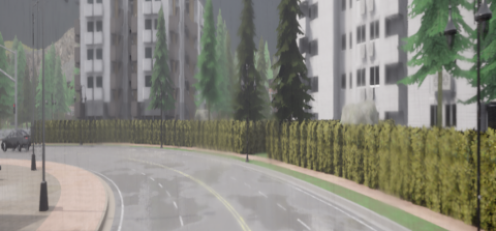} &
                    \includegraphics[width=\dimexpr\linewidth/3\relax]{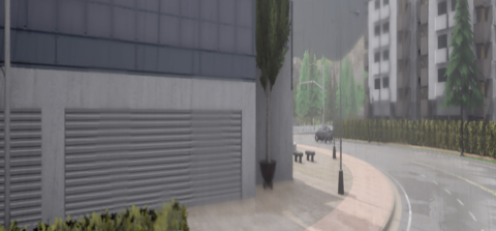} \\
                \end{tabular}
            \end{minipage}} &
            \raisebox{-0.5\height}{\includegraphics[width=0.14\linewidth]{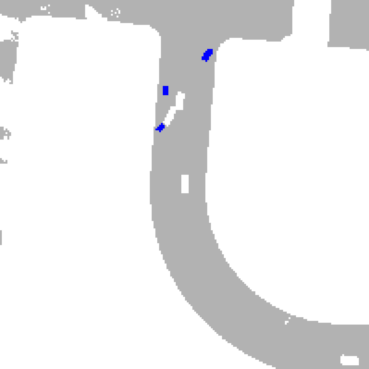}} &
            \raisebox{-0.5\height}{\includegraphics[width=0.14\linewidth]{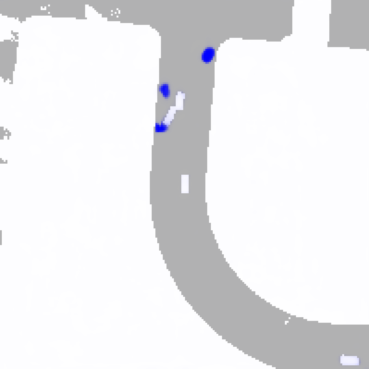}} &
            \raisebox{-0.5\height}{\includegraphics[width=0.14\linewidth]{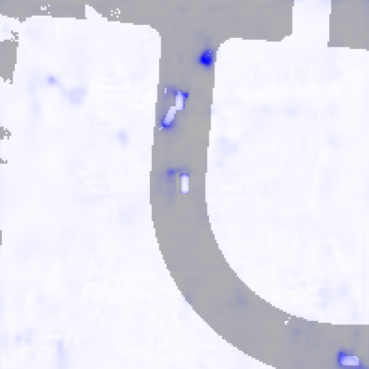}} &
            \raisebox{-0.5\height}{\includegraphics[width=0.14\linewidth]{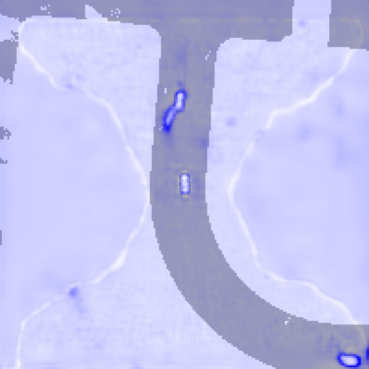}} &
            \raisebox{-0.5\height}{\includegraphics[width=0.14\linewidth]{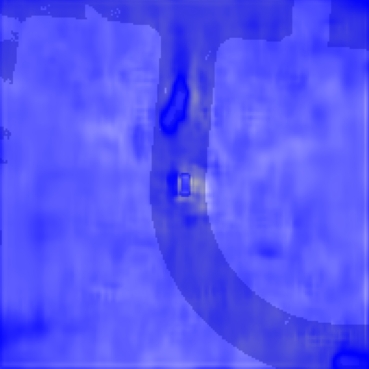}} \\
        \end{tabular}
    \end{minipage}}\\

    \subfloat[nuScenes]{%
    \begin{minipage}[b]{\textwidth}
        \begin{tabular}{@{}c@{}c@{}c@{}c@{}c@{}c@{}}
            \tiny\textbf{Camera Input} &
            \tiny\textbf{GT OOD} &
            \tiny\textbf{CVUA (ours)} &
            \tiny\textbf{EDL-UFCE} &
            \tiny\textbf{EDL} &
            \tiny\textbf{Energy} \\
            \raisebox{-0.1\height}{%
            \begin{minipage}[c]{0.30\linewidth}
                \centering
                \setlength{\tabcolsep}{0pt}%
                \renewcommand{\arraystretch}{0}%
                \begin{tabular}{@{}ccc@{}}
                    \includegraphics[width=\dimexpr\linewidth/3\relax]{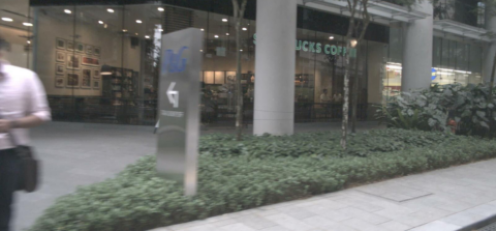} &
                    \includegraphics[width=\dimexpr\linewidth/3\relax]{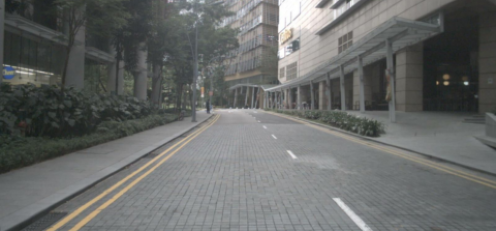} &
                    \includegraphics[width=\dimexpr\linewidth/3\relax]{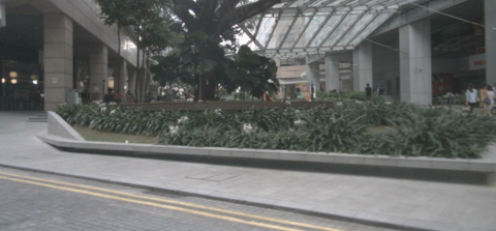} \\
                    \includegraphics[width=\dimexpr\linewidth/3\relax]{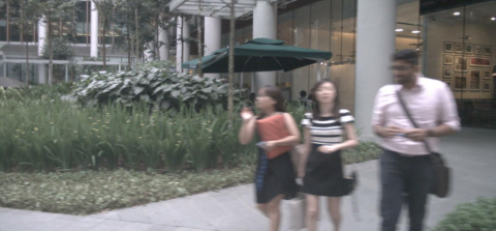} &
                    \includegraphics[width=\dimexpr\linewidth/3\relax]{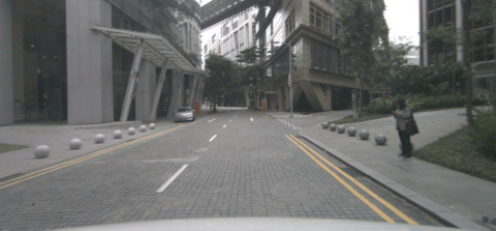} &
                    \includegraphics[width=\dimexpr\linewidth/3\relax]{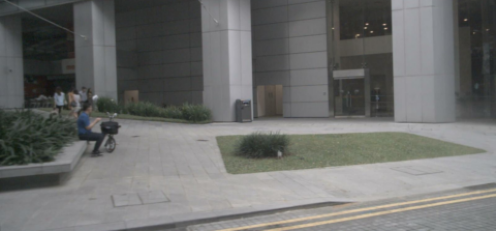} \\
                \end{tabular}
                \text{(NuScenes)}
            \end{minipage}} &
            \raisebox{-0.5\height}{\includegraphics[width=0.14\linewidth]{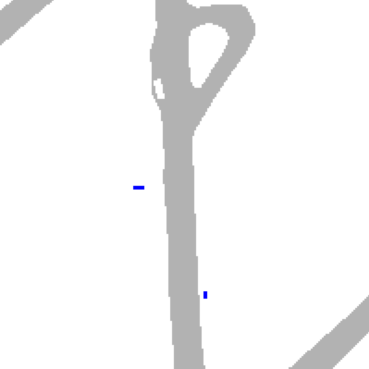}} &
            \raisebox{-0.5\height}{\includegraphics[width=0.14\linewidth]{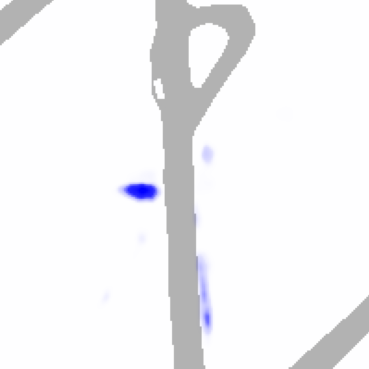}} &
            \raisebox{-0.5\height}{\includegraphics[width=0.14\linewidth]{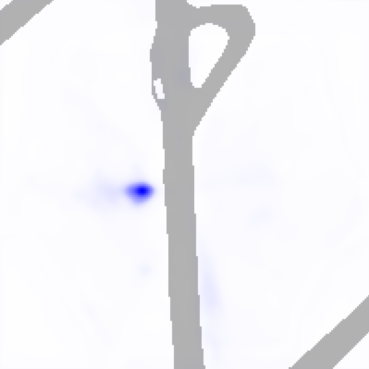}} &
            \raisebox{-0.5\height}{\includegraphics[width=0.14\linewidth]{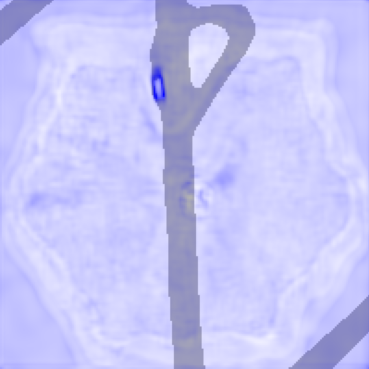}} &
            \raisebox{-0.5\height}{\includegraphics[width=0.14\linewidth]{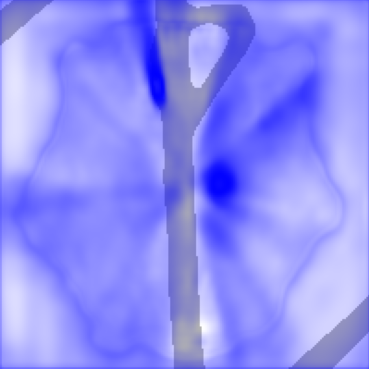}} \\
            \raisebox{-0.1\height}{%
            \begin{minipage}[c]{0.30\linewidth}
                \centering
                \setlength{\tabcolsep}{0pt}%
                \renewcommand{\arraystretch}{0}%
                \begin{tabular}{@{}ccc@{}}
                    \includegraphics[width=\dimexpr\linewidth/3\relax]{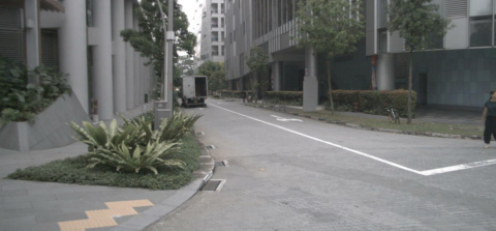} &
                    \includegraphics[width=\dimexpr\linewidth/3\relax]{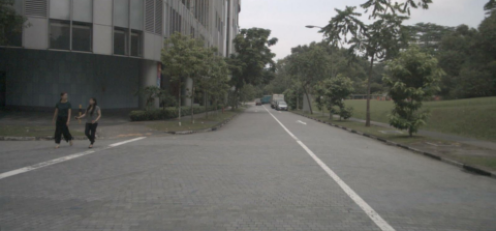} &
                    \includegraphics[width=\dimexpr\linewidth/3\relax]{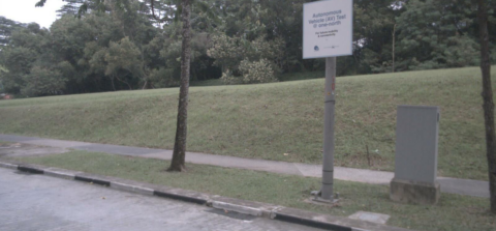} \\
                    \includegraphics[width=\dimexpr\linewidth/3\relax]{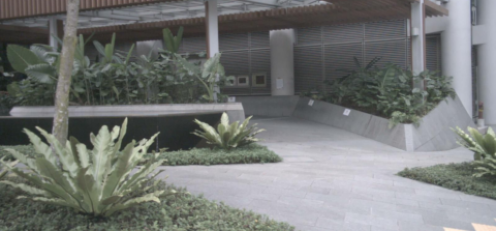} &
                    \includegraphics[width=\dimexpr\linewidth/3\relax]{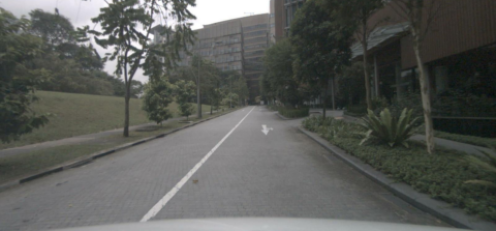} &
                    \includegraphics[width=\dimexpr\linewidth/3\relax]{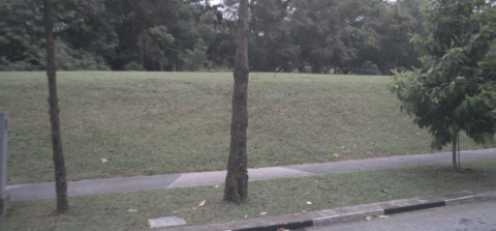} \\
                \end{tabular}
            \end{minipage}} &
            \raisebox{-0.5\height}{\includegraphics[width=0.14\linewidth]{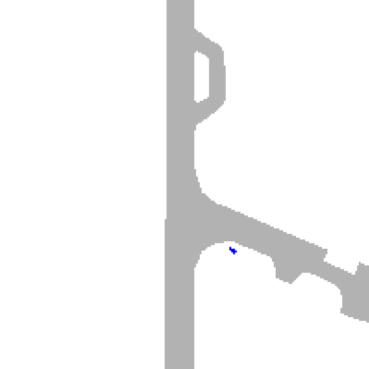}} &
            \raisebox{-0.5\height}{\includegraphics[width=0.14\linewidth]{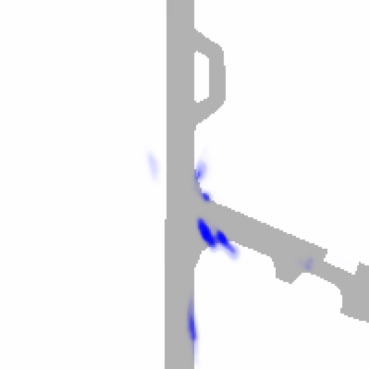}} &
            \raisebox{-0.5\height}{\includegraphics[width=0.14\linewidth]{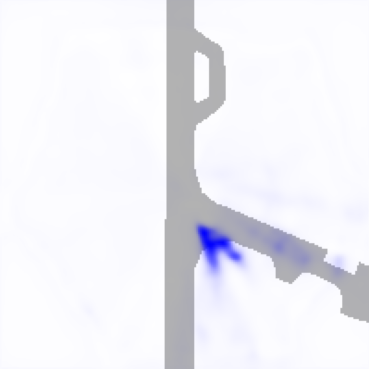}} &
            \raisebox{-0.5\height}{\includegraphics[width=0.14\linewidth]{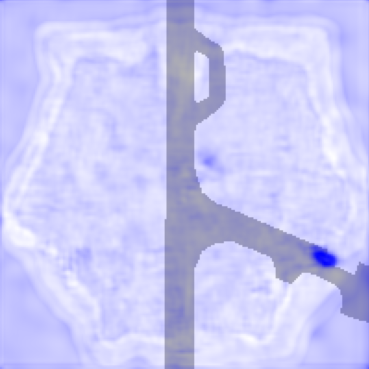}} &
            \raisebox{-0.5\height}{\includegraphics[width=0.14\linewidth]{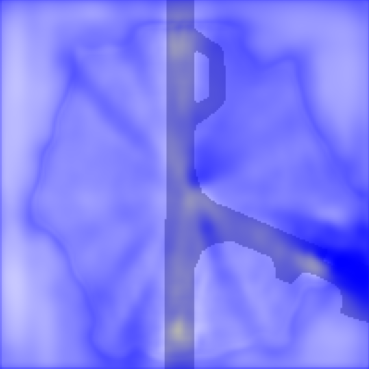}} \\
        \end{tabular}
    \end{minipage}}
    \caption{Epistemic-uncertainty maps for two CARLA and two NuScenes scenes. Columns show the camera inputs, ground-truth OOD mask, CVUA, EDL-UFCE~\cite{yu2024predictive}, EDL~\cite{ancha2024deep}, and energy score. Blue indicates larger uncertainty within a panel. Each uncertainty panel is normalized independently for visualization, so cross-method magnitudes should be compared using Table~\ref{table:bev_space_ood_detection_results}.}
    \label{fig:ood_grid_comparison}
\end{figure*}

\feng{Existing BEV UQ approaches, including dropout, deep ensembles, and evidential deep learning (EDL), estimate uncertainty primarily in the BEV output space~\cite{yu2024predictive,asad2025towards}. 
They do not explicitly align BEV uncertainty with uncertainty measured in the camera view, where spatial and geometric information is more directly preserved. 
A recent method,  UFCE~\cite{yu2024predictive}, improves evidential calibration and class weighting for BEVSS, but it does not provide cross-view uncertainty alignment. 
As demonstrated in Fig.~\ref{fig:ood_grid_comparison}, the resulting aleatoric and epistemic uncertainty maps can fail to reflect OOD regions after camera-to-BEV transformation.}

We propose cross-view uncertainty alignment (CVUA), which explicitly models and transfers uncertainty during the camera-to-BEV transformation. CVUA estimates predictive uncertainty in the camera view, maps it into BEV using geometry and depth, and aligns it with BEV uncertainty. Because OOD cells are rare and mapping errors can enlarge high-uncertainty regions, a Top-$k$ regularization loss aligns selected cells within mapped high-uncertainty regions. CVUA training requires data that contain pseudo OOD samples. CVUA does not use OOD labels during training. We test on true OOD object classes that differ from the pseudo OOD classes used during training. The camera-view estimator and mapping are removed at inference.

Our contributions are summarized as follows:
\begin{itemize}
    \item We introduce CVUA to explicitly map camera-view uncertainty into BEV and align it with BEV uncertainty during training.
    \item We introduce a Top-$k$ uncertainty-alignment loss for rare mapped high-uncertainty regions and establish its variational form, zero-loss consistency, and stability bounds.
    \item Experiments on CARLA and NuScenes with LSS, CVT, CycleBEV, SimpleBEV, and GaussianLSS show improved OOD detection with comparable vehicle IoU.
\end{itemize}

\textbf{Code, data splits, and trained models are available at }\url{https://github.com/UTD-Autopilot/UncertaintyBEVMapping}.

\section{Related Work}
\label{sect:related-work}

\paragraph{Camera-based BEVSS.}
Camera-only BEVSS methods transform multi-camera information into a top-down representation using different mechanisms. LSS~\cite{Philion2020LiftSS}, BEVDepth~\cite{li2022bevdepthacquisitionreliabledepth}, and BEVStereo~\cite{li2022bevstereo} lift image features using estimated depth. CVT~\cite{zhou2022cross} and BEVFormer~\cite{li2024bevformer} use cross-view attention. SimpleBEV~\cite{harley2023simple} and PointBEV~\cite{chambon2024pointbev} project predefined 3D coordinates into the images and sample features, while GaussianLSS~\cite{Lu_2025_CVPR} uses 3D Gaussian splatting. CycleBEV~\cite{hong2026cyclebev} regularizes view-transformation networks during training through view cycle consistency; we denote its CVT instantiation as CycleBEV. A recent survey summarizes the broader design space of vision-centric BEV perception~\cite{ma2024vision}. These distinct camera-to-BEV transformations motivate studying uncertainty across the two representations.

\paragraph{Robust BEV representation learning.}
Related work improves BEV robustness through multi-sensor fusion, feature alignment, and domain generalization. BEVFusion~\cite{liu2023bevfusion} constructs a unified representation from cameras and LiDAR. MetaBEV~\cite{ge2023metabev} addresses sensor failures, GraphBEV~\cite{song2024graphbev} improves camera--LiDAR feature alignment for 3D detection, and BEV-DG~\cite{li2023bevdg} studies cross-modal domain generalization. These methods address robustness of features, sensors, or domains. They do not formulate alignment between mapped camera-view uncertainty and uncertainty predicted in a camera-only BEV output.

\paragraph{UQ for camera-view semantic segmentation.}
Prior camera-view segmentation work has studied sampling-based Bayesian uncertainty~\cite{mukhoti2018evaluating}, calibrated confidence estimation~\cite{guo2017calibration}, deterministic uncertainty estimation~\cite{mukhoti2021deep}, and EDL~\cite{ancha2024deep}. These methods estimate aleatoric uncertainty, epistemic uncertainty, or both on the image grid. They provide camera-view uncertainty estimators that can be used by our framework, but they do not address alignment with uncertainty in a BEV output.

\paragraph{UQ for BEVSS.}
Asad et al.~\cite{asad2025towards} study the related task of BEV OOD object detection by fine-tuning LSS with random vehicle patches and the NuScenesOOD dataset, using separate outputs for known and unknown objects. Yu et al.~\cite{yu2024predictive} benchmark dropout, deep ensembles, and EDL across BEVSS datasets and backbones. They also introduce UFCE to improve evidential calibration and class weighting. These approaches estimate uncertainty in the BEV output space and do not explicitly align it with uncertainty measured before the camera-to-BEV transformation. CVUA addresses this distinction by mapping camera-view uncertainty into BEV and aligning the mapped uncertainty with BEV uncertainty during training.

\section{Preliminaries}

\subsection{BEVSS and Evidential Uncertainty}
\label{sect:prelim-BEVSS}
Let $\mathbf X=\{\mathbf X_k,\mathbf E_k,\mathbf I_k\}_{k=1}^{K}$ denote $K$ synchronized RGB images and their extrinsic and intrinsic calibration matrices. A BEVSS backbone maps $\mathbf X$ to outputs for $N$ BEV cells and $C$ semantic classes. We evaluate LSS~\cite{Philion2020LiftSS}, CVT~\cite{zhou2022cross}, CycleBEV~\cite{hong2026cyclebev}, SimpleBEV~\cite{harley2023simple}, and GaussianLSS~\cite{Lu_2025_CVPR}. These configurations cover depth lifting, cross-view attention, view cycle consistency, coordinate-based feature sampling, and Gaussian splatting.

In the EDL formulation, the backbone produces nonnegative evidence $\bm e_i\in\mathbb R_+^C$ for each cell. The corresponding Dirichlet parameters, predictive mean, and total strength are
\begin{equation}
\bm\alpha_i=\bm e_i+\mathbf 1,\qquad
\bar{\mathbf p}_i=\frac{\bm\alpha_i}{\alpha_{i,0}},\qquad
\alpha_{i,0}=\sum_{c=1}^{C}\alpha_{i,c}.
\label{eqn:Dirichlet-strength}
\end{equation}
Following~\cite{yu2024predictive}, we compute the cell-wise aleatoric and epistemic uncertainty as
\begin{equation}
u_i^{\mathrm{alea}}=1-\max\nolimits_c\bar p_{i,c},
\qquad
u_i^{\mathrm{epis}}=\frac{C}{\alpha_{i,0}}.
\label{eq:uncertainties}
\end{equation}
The first quantity measures ambiguity in the predictive mean. The second is Dirichlet vacuity: low total strength gives high epistemic uncertainty. CVUA is formulated for uncertainty alignment in general; our experiments use the epistemic quantity in Eq.~\eqref{eq:uncertainties}.

\subsection{Camera-to-BEV Densification}
Geometric projection of camera pixels into BEV produces sparse points because of occlusion, limited fields of view, and depth sampling. CVUA uses Delaunay triangulation to densify the pixel-to-cell correspondence map. Foreground-class correspondences are overlaid with priority, as detailed in Sec.~\ref{sec:camera_to_bev}.

\begin{figure*}[ht!]
    \centering
    \subfloat[Training Stage]{%
        \includegraphics[width=\linewidth]{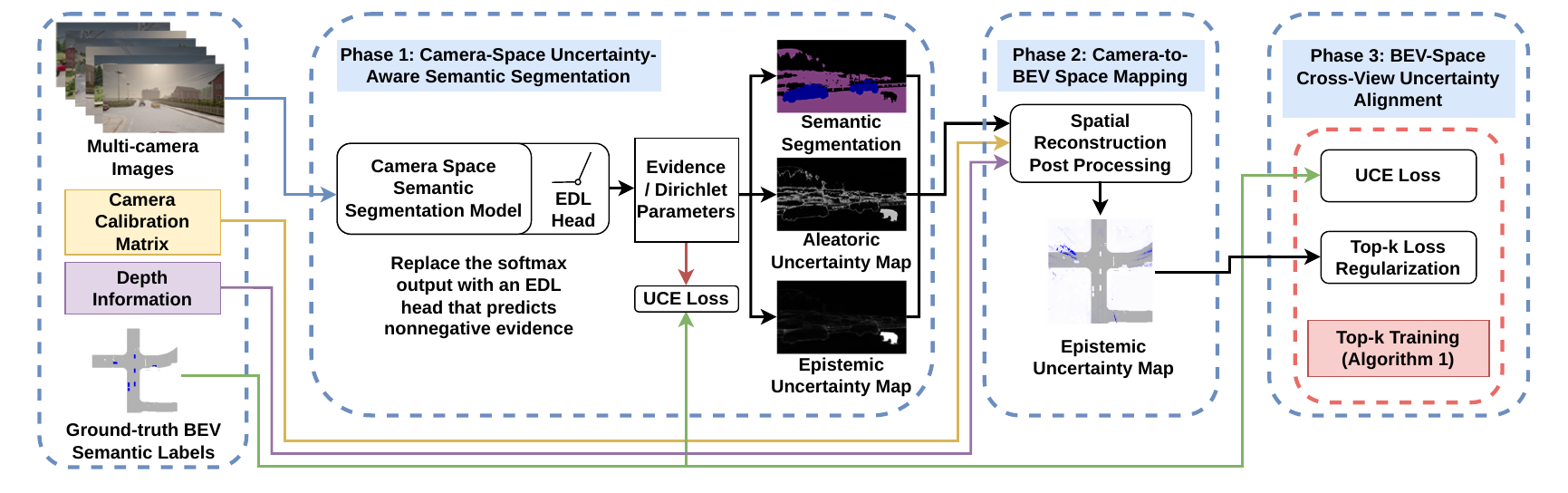}%
    }
\vspace{-2mm}
    \subfloat[Inference Stage]{%
        \includegraphics[width=\linewidth]{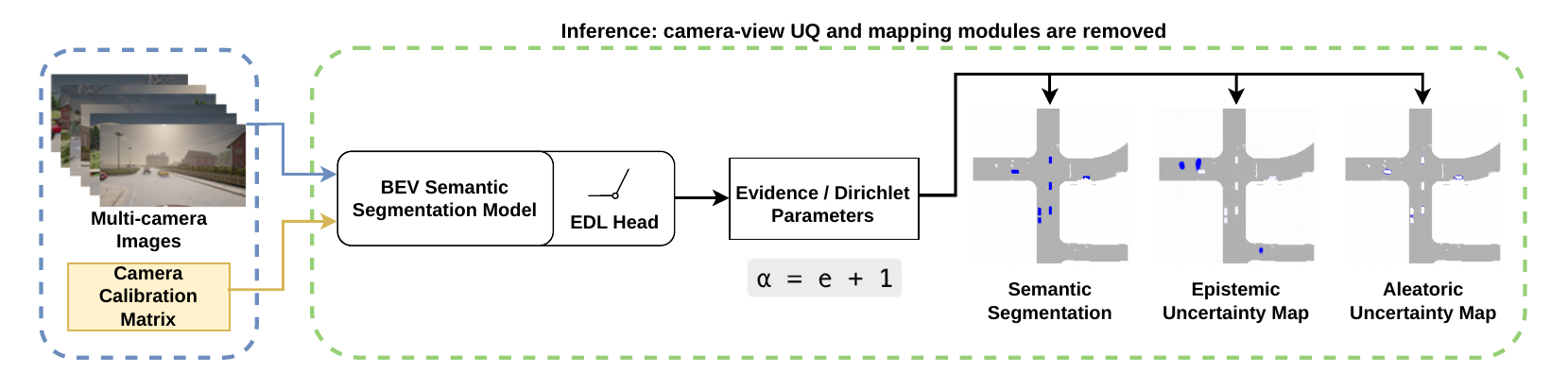}%
    }
    \caption{
\textbf{Overview of the proposed Cross-View Uncertainty Alignment (CVUA) framework.}
\textbf{Training} consists of three phases.
\textit{(1) Camera-view uncertainty estimation}: an uncertainty-aware camera-view semantic segmentation model produces dense pixel-level epistemic uncertainty maps.
\textit{(2) Camera-to-BEV mapping}: high-uncertainty camera pixels are projected and densified in BEV space to obtain candidate high-uncertainty regions.
\textit{(3) BEV-space uncertainty alignment}: Top-$k$ regularization aligns BEV epistemic uncertainty within the mapped regions while reducing sensitivity to noisy projections.
\textbf{Inference} uses only the BEVSS backbone with its EDL head; the camera-view uncertainty estimator, depth-assisted mapping, and cross-view alignment modules are removed.
}

    \vspace{-3mm}
    \label{fig:framework}
\end{figure*}

\section{Our Cross-View Uncertainty Alignment (CVUA) Framework}
\label{sec:cvua-framework}
Before presenting the technical details, we briefly summarize the end-to-end CVUA workflow shown in Fig.~\ref{fig:framework}. During \emph{training}, CVUA estimates predictive uncertainty in the camera view and transfers it into BEV through geometry-aware mapping. The mapped camera-view uncertainty is then aligned with the uncertainty predicted by the BEVSS model. The framework can be applied to different uncertainty quantities when a corresponding uncertainty estimator and alignment objective are available. In our experiments, we instantiate CVUA with epistemic uncertainty. We use Dirichlet vacuity as the BEV epistemic uncertainty and apply per-frame Top-$k$ regularization within the mapped high-uncertainty regions. During \emph{inference}, CVUA requires only the BEVSS backbone. The camera-view uncertainty estimator and camera-to-BEV uncertainty mapping are used only for training.

\subsection{Problem Formulation}
\label{sec:problem_formulation}

We formulate training over tuples
\begin{equation}
\mathcal{D}=\{(\mathbf X^{(n)},\mathbf Y^{(n)},
\mathbf U_{\mathrm{epis}}^{(n)})\}_{n=1}^{M},
\label{eq:training-data}
\end{equation}
where $\mathbf Y^{(n)}\in\{1,\ldots,C\}^{N}$ is the ordinary BEV semantic target. It contains no OOD labels. The auxiliary maps $\mathbf U_{\mathrm{epis}}^{(n)}=\{\mathbf U_{\mathrm{epis},k}^{(n)}\}_{k=1}^{K}$ are raw-pixel camera-view epistemic uncertainty estimates, not semantic OOD labels. CVUA trains the BEVSS model to preserve ID segmentation accuracy and align BEV uncertainty with uncertainty transferred from the camera view. The camera-view estimator and geometric mapping are used only during training.

\subsection{Camera-to-BEV Mapping for Uncertainty Alignment}
\label{sec:camera_to_bev}

\begin{figure*}[ht]
    \centering
    \subfloat[Pixel-to-cell correspondences.\label{fig:mapping_pixels}]{%
    \begin{minipage}{0.22\textwidth}
        \includegraphics[width=\linewidth]{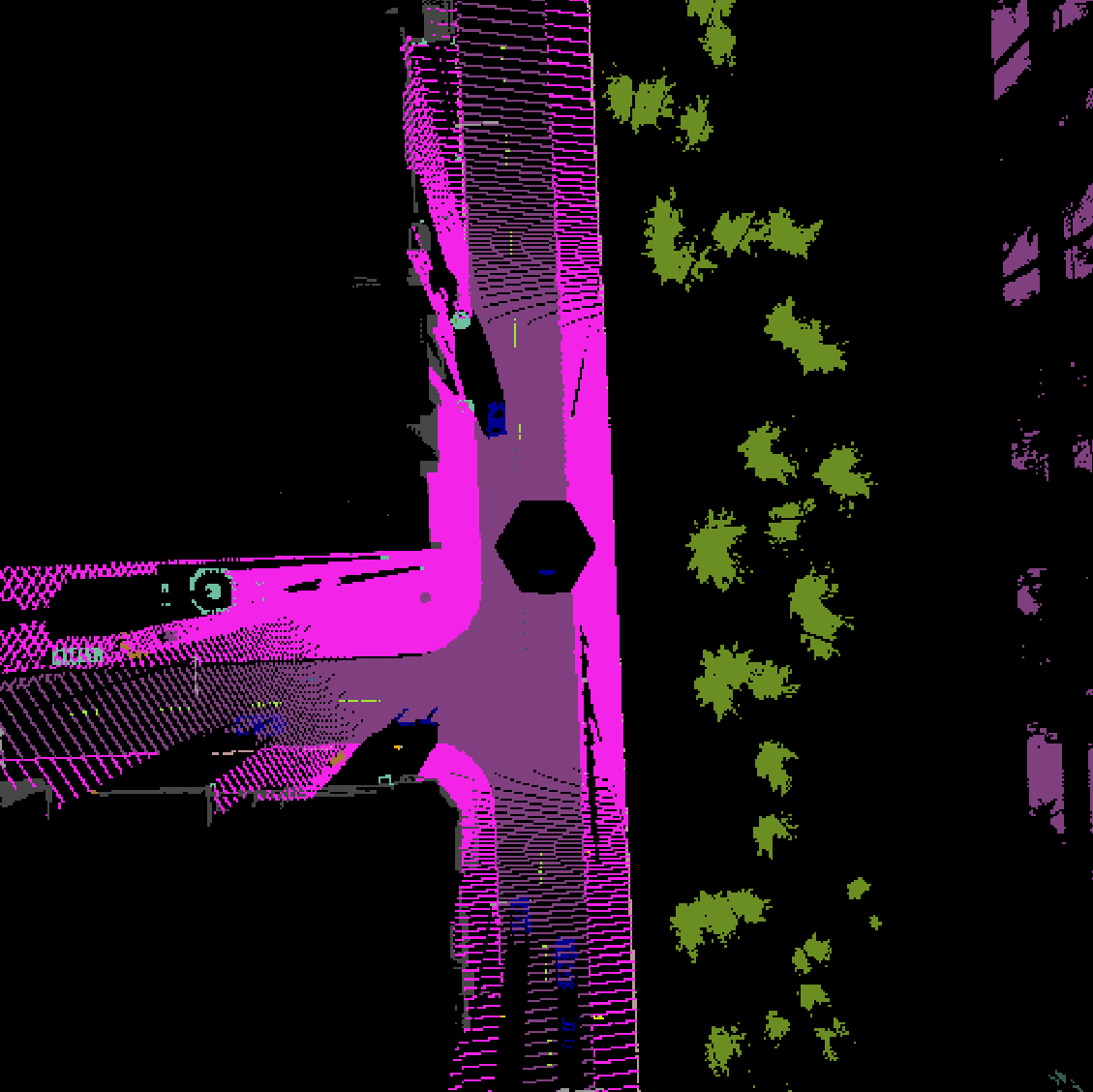}
    \end{minipage}}
    \hfill
    \subfloat[Delaunay densification.\label{fig:mapping_triangles}]{%
    \begin{minipage}{0.22\textwidth}
        \includegraphics[width=\linewidth]{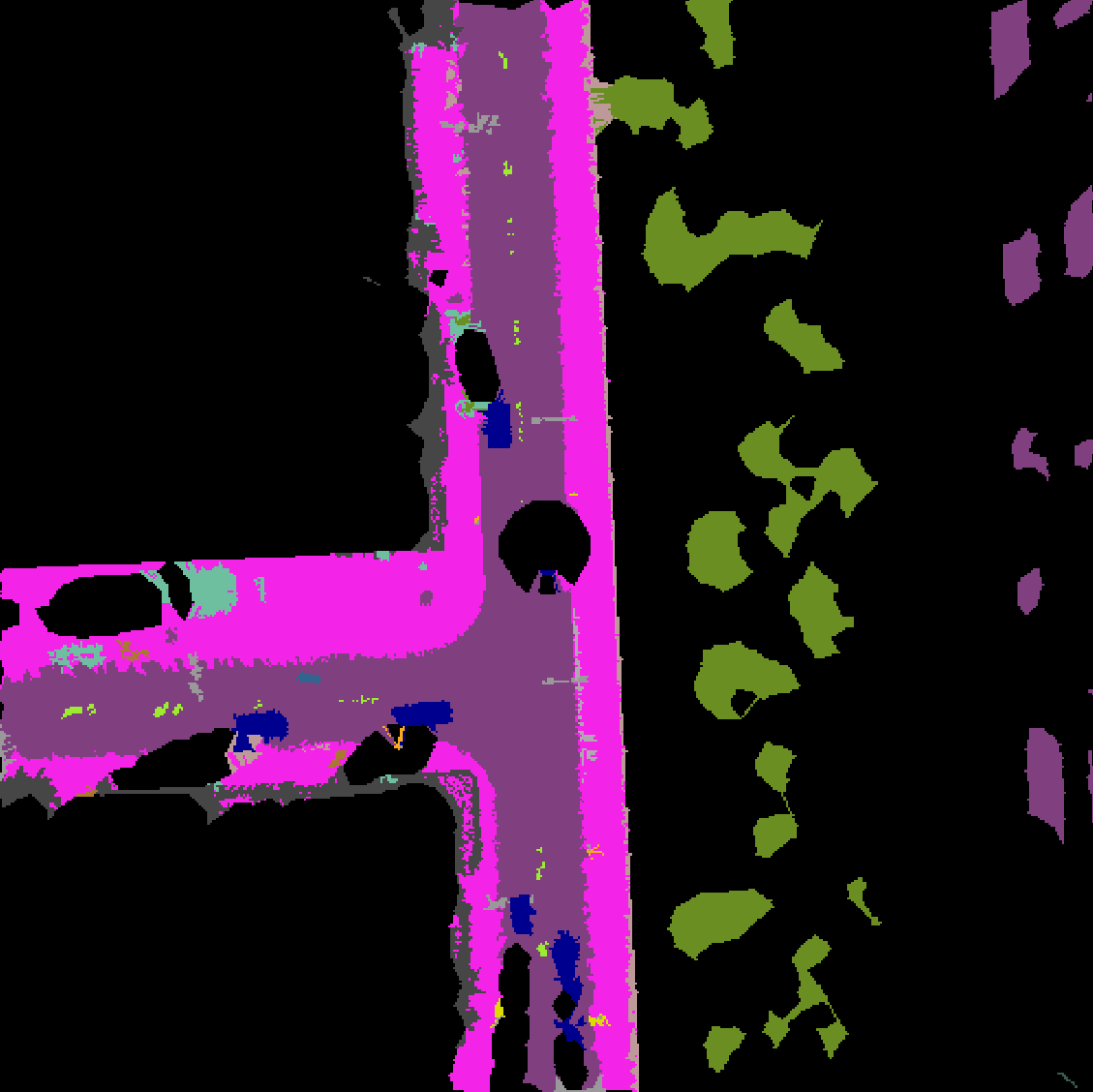}
    \end{minipage}}
    \hfill
    \subfloat[Densified semantic map.\label{fig:mapping_reconstructed}]{%
    \begin{minipage}{0.22\textwidth}
        \centering
        \includegraphics[width=\linewidth]{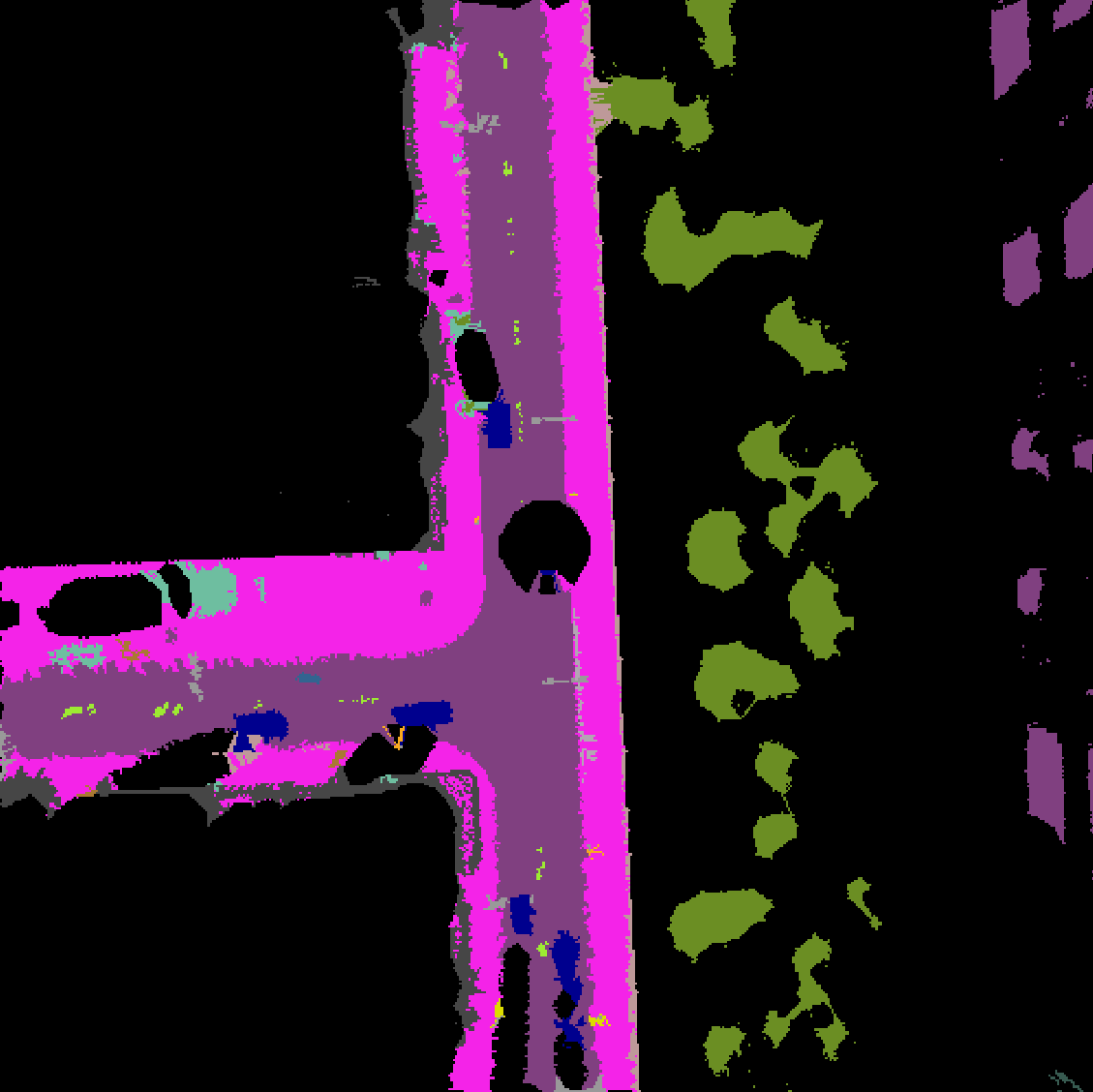}
    \end{minipage}}
    \hfill
    \subfloat[Ground-truth semantic map.\label{fig:mapping_gt}]{%
    \begin{minipage}{0.22\textwidth}
        \includegraphics[width=\linewidth]{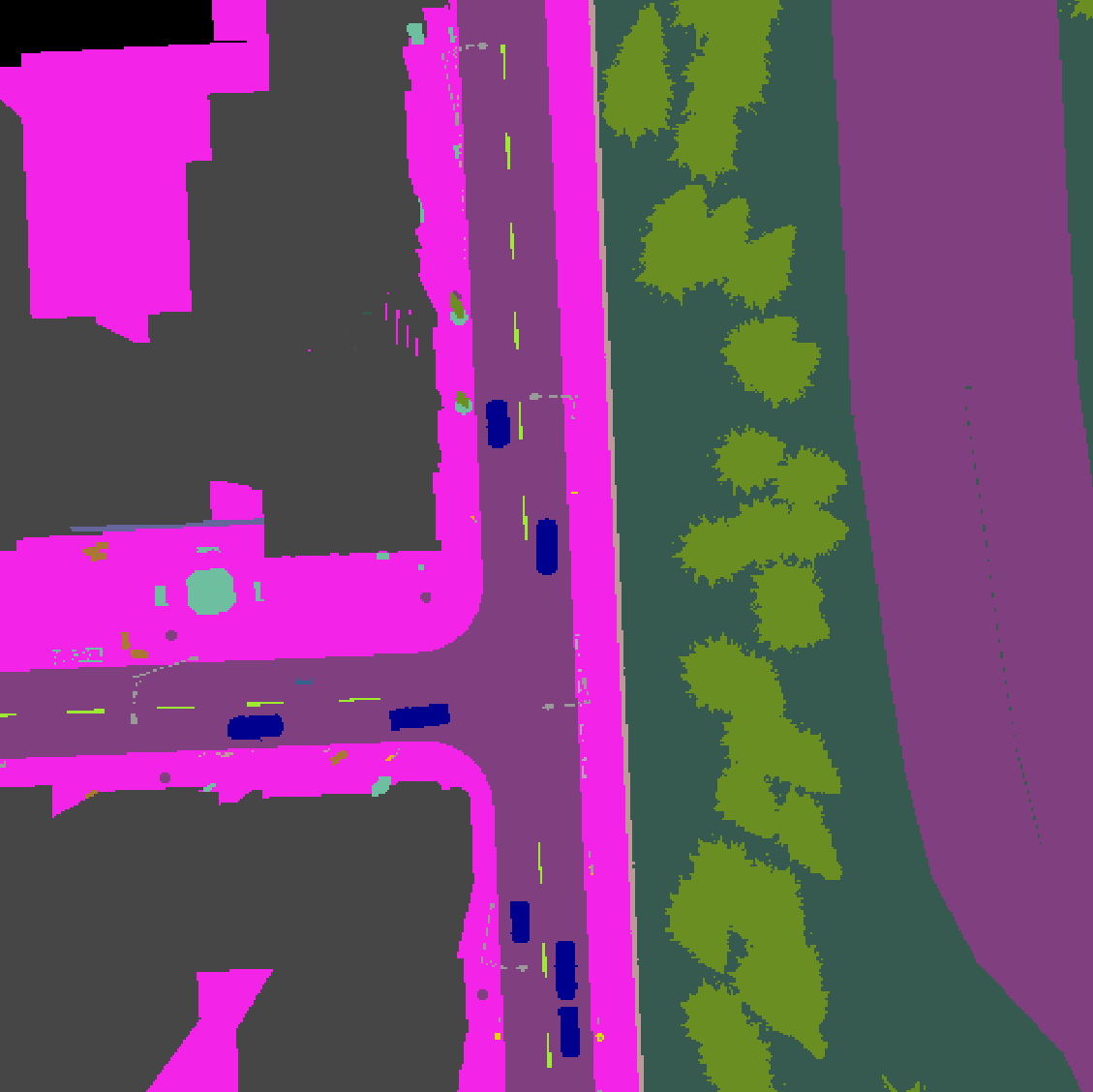}
    \end{minipage}}

    \caption{\label{fig:mapping} Camera-to-BEV mapping. Raw projection is sparse; Delaunay triangulation densifies the projected points. The reconstructed region can exceed the ground-truth extent, motivating focused Top-$k$ alignment.}
\end{figure*}

For camera $q$, let $\mathbf p=(u,v,1)^\top$ be a pixel in homogeneous image coordinates, $z_q(u,v)$ its depth, $\mathbf K_q$ its intrinsic matrix, and $\mathbf T_{e\leftarrow q}$ the camera-to-ego transform. Its ego-frame location and BEV cell are
\begin{equation}
\begin{aligned}
\mathbf x_e&=\mathbf T_{e\leftarrow q}
\begin{bmatrix}z_q(u,v)\mathbf K_q^{-1}\mathbf p\\1\end{bmatrix},\\
r&=\left\lfloor\frac{x_{e,y}-y_{\min}}{\Delta}\right\rfloor,
&c&=\left\lfloor\frac{x_{e,x}-x_{\min}}{\Delta}\right\rfloor,
\end{aligned}
\label{eq:camera-bev-projection}
\end{equation}
after applying the dataset-specific axis convention. Here $\Delta=0.5$ m and $x_{\min}=y_{\min}=-50$ m. The mapping requires pixel-level depth information. This information can come from a depth camera, a depth estimation model, or projected LiDAR data. Depth and mapping are required only during training.

Direct projection is sparse because of occlusion, limited fields of view, and perspective. We pool the six cameras in a fixed order and retain the source-camera and source-pixel index for every projected point. Delaunay triangulation is performed on a one-in-ten spatial subsample, and triangles whose coordinate span exceeds 2 m are discarded. The resulting correspondence map is then recomputed for each predicted foreground semantic class. These class-specific maps are overlaid on the initial map so that foreground correspondences take priority when projected observations overlap. Ground-truth camera labels replace the predicted labels only in the ablation in Table~\ref{table:camera_uncertainty_cues}. Each retained BEV cell retrieves the uncertainty value of its associated camera pixel rather than interpolating uncertainty values between pixels. Let $\widetilde u_i^{\mathrm{cam}}\in[0,1]$ denote this mapped and densified camera-view uncertainty. The uncertainty type is determined by the camera-view estimator and alignment objective; our experiments use epistemic uncertainty. Figure~\ref{fig:mapping} illustrates that densification can expand the mapped region beyond the ground-truth object extent.

\subsection{Top-\texorpdfstring{$k$}{k} Uncertainty Regularization for Cross-View Alignment}
\label{sec:top_k_bev_alignment}

\paragraph{Motivation.}
OOD detection in BEV semantic segmentation is highly imbalanced. Background cells dominate the BEV grid, while OOD regions are rare and spatially clustered. Averaging regularization over all cells can dilute the OOD uncertainty signal, while a maximum can be sensitive to isolated mapping errors. We therefore use an average top-$k$ (AT-$k$) uncertainty regularizer within the mapped high-uncertainty regions.

\paragraph{Mapped camera-uncertainty support.}
Let $\widetilde{u}^{\mathrm{cam}}_i(\mathbf X)$ be the camera-view uncertainty after projection and densification. We construct the candidate set
\begin{equation}
\Omega(\mathbf X)=\{i:\widetilde{u}^{\mathrm{cam}}_i(\mathbf X)\geq\tau\},
\label{eq:candidate-support}
\end{equation}
where $\tau$ is a mapping threshold. The mapped camera-view uncertainty determines where the alignment constraint is applied. No OOD labels enter this constraint. For the epistemic uncertainty used in our experiments, the intended cross-view alignment is
\begin{equation}
\widetilde{u}^{\mathrm{cam}}_i(\mathbf X)\geq\tau
\quad\Longrightarrow\quad
u_i^{\mathrm{epis}}(\mathbf X)=\frac{C}{\alpha_{i,0}}\ \longrightarrow\ 1.
\label{eq:alignment-constraint}
\end{equation}
Equation~\eqref{eq:alignment-constraint} states that high mapped camera-view epistemic uncertainty should correspond to high BEV epistemic uncertainty at the same cell. Other uncertainty types can use the same mapping framework with an appropriate BEV uncertainty measure and alignment loss.
The mapped magnitude is used to define the alignment support $\Omega(\mathbf X)$; it is not used as a pointwise regression target. Within this support, the BEV target is the maximum-vacuity Dirichlet distribution $\mathrm{Dir}(\mathbf 1)$, and Top-$k$ selects the largest discrepancies from that target. This is the precise meaning of uncertainty alignment in our EDL instantiation.

\paragraph{Supervised evidential loss.}
For every labeled training frame, the supervised term uses uncertainty-aware cross-entropy (UCE) together with negative Dirichlet entropy:
\begin{equation}
\begin{aligned}
\mathcal{L}_{\text{sup}}(\mathbf X,\mathbf Y;\bm\theta)
&=\mathcal{L}_{\text{UCE}}(\mathbf X,\mathbf Y;\bm\theta)
+\beta\mathcal{L}_{\text{ENT}}(\mathbf X;\bm\theta),\\
\mathcal{L}_{\text{ENT}}(\mathbf X;\bm\theta)
&=-\frac{1}{N}\sum_{i=1}^{N}
\mathbb H\!\left[\mathrm{Dir}(\bm\alpha_i)\right].
\label{eq:supervised-edl}
\end{aligned}
\end{equation}
Here $\mathbb H[\cdot]$ denotes differential entropy and $\beta$ is its weight. Let $\bm{\alpha}_i(\mathbf{X};\bm\theta)$ denote the Dirichlet parameters predicted for cell $i$.
The UCE term minimizes the expected cross-entropy under $\mathbf{p}_i\!\sim\!\mathrm{Dir}(\bm{\alpha}_i)$:
\begin{align}
\mathcal{L}_{\text{UCE}}(\bm{\theta},\mathbf{X},\mathbf{Y})
&= \frac{1}{N}\sum\nolimits_{i=1}^{N}\;
\mathbb{E}_{\mathbf{p}_i \sim \mathrm{Dir}(\bm{\alpha}_i)}
\big[\,\mathbb{H}(\mathbf{p}_i,\mathbf{Y}_i)\,\big] \nonumber \\
&= \frac{1}{N}\sum\nolimits_{i=1}^{N} \sum\nolimits_{c=1}^{C}
Y_{i,c}\,\big(\psi(\alpha_{i,0})-\psi(\alpha_{i,c})\big),
\end{align}
where $\psi(\cdot)$ is the digamma function and $\alpha_{i,0}=\sum_{c=1}^{C}\alpha_{i,c}$.

\paragraph{KL-based uncertainty alignment discrepancy.}
For each candidate cell, the target of epistemic uncertainty alignment is the uniform Dirichlet distribution $\mathrm{Dir}(\mathbf 1)$. This distribution has maximum vacuity under the parameterization $\bm\alpha_i=\bm e_i+\mathbf 1$. We measure the discrepancy between the predicted BEV Dirichlet distribution and this target as
\begin{equation}
d_i(\mathbf{X}) := \mathrm{KL}\!\left(
\mathrm{Dir}(\bm{\alpha}_i)\,\|\,\mathrm{Dir}(\mathbf{1})\right).
\label{eq:kl_alignment}
\end{equation}
The value $d_i$ is a regularization loss, not an uncertainty score. A large $d_i$ means that the BEV Dirichlet distribution is far from the maximum-vacuity target specified for cells in $\Omega(\mathbf X)$. Proposition~\ref{prop:kl-vacuity} proves that zero discrepancy is equivalent to maximum BEV epistemic uncertainty under the EDL parameterization.

Let $k_{\mathbf X}=\min(k,|\Omega(\mathbf X)|)$. When the candidate set is nonempty, the proposed per-frame AT-$k$ alignment loss is
\begin{equation}
\mathcal{L}_{\text{AT-}k}(\mathbf{X};\bm{\theta})
= \frac{1}{k_{\mathbf X}}\sum_{i \in \mathrm{TopK}(\Omega(\mathbf{X}),\, d(\mathbf{X}),\, k_{\mathbf X})} d_i(\mathbf{X}),
\label{eqn:AT-k-term}
\end{equation}
and it is zero when $\Omega(\mathbf X)$ is empty. Selection is performed independently for each frame, and the loss is averaged over frames with candidates. The Top-$k$ operator selects the largest alignment discrepancies. Section~\ref{sec:theoretical-properties} establishes the relation between this objective and BEV epistemic uncertainty.

\paragraph{Final objective.}
CVUA combines the supervised and alignment terms as
\begin{equation}
\label{eq:top_k}
\mathcal{L}(\mathcal{D};\bm{\theta})
= \mathbb E_{(\mathbf X,\mathbf Y,\mathbf U_{\mathrm{epis}})\sim\mathcal D}
\!\left[\mathcal{L}_{\text{sup}}(\mathbf X,\mathbf Y;\bm\theta)
+\gamma\mathcal{L}_{\text{AT-}k}(\mathbf X;\bm\theta)\right],
\end{equation}
where $\gamma$ controls the alignment strength. The semantic target trains the ID segmentation task, while the mapped camera-view uncertainty supplies the cross-view uncertainty alignment target. At inference, OOD detection uses the epistemic uncertainty $u_i^{\mathrm{epis}}=C/\alpha_{i,0}$. The KL discrepancy $d_i$ is used only in the training objective.

Algorithm~\ref{algo:bev_training} summarizes the per-frame candidate construction, AT-$k$ evaluation, and parameter update for the CVUA objective.

\vspace{1mm}
\noindent \textbf{Time complexity.}
\feng{
Let $M$ denote the per-frame forward/backward cost of the BEVSS backbone, $N$ the number of BEV cells, $P$ the number of projected points used for Delaunay densification, and $\bar{\Omega}\leq N$ the average number of candidate cells used for uncertainty alignment. Over $T$ epochs on $|\mathcal{D}|$ training frames, backbone optimization costs $O(T|\mathcal{D}|M)$. Camera-to-BEV projection and densification contribute $O(T|\mathcal{D}|(N+P\log P))$, while Top-$k$ selection contributes $O(T|\mathcal{D}|\bar{\Omega}\log(B\bar{\Omega}))$ under standard sorting. Thus, the total complexity is
\[
O\!\left(
T|\mathcal{D}|
\left[
M + N + P\log P + \bar{\Omega}\log(B\bar{\Omega})
\right]
\right).
\]
Since modern BEV backbones typically dominate these auxiliary operations, CVUA adds modest training overhead from projection, densification, and candidate selection, while introducing no additional inference-time modules.}

\begin{algorithm}[t]
\caption{Optimization of the CVUA objective}
\label{algo:bev_training}
\footnotesize
\begin{algorithmic}[1]
\Require Training tuples $\mathcal D$, threshold $\tau$, Top-$k$ value $k$, weights $\beta,\gamma$, learning rate $\eta$, epochs $T$
\Ensure Optimized BEVSS parameters $\bm\theta$
\State Initialize $\bm\theta$
\For{$t=1$ to $T$}
  \For{each batch $(\mathbf X,\mathbf Y,\mathbf U_{\mathrm{epis}})\sim\mathcal D$}
    \State Predict $\{\bm\alpha_i\}_{i=1}^{N}$ and compute $\mathcal L_{\mathrm{sup}}$ by Eq.~\eqref{eq:supervised-edl}
    \For{each frame $\mathbf X_b$ in the batch}
      \State Map $\mathbf U_{\mathrm{epis},b}$ to $\widetilde{\mathbf u}^{\mathrm{cam}}_b$ and form $\Omega(\mathbf X_b)$ by Eq.~\eqref{eq:candidate-support}
      \If{$\Omega(\mathbf X_b)\neq\varnothing$}
        \State Compute $d_i$ by Eq.~\eqref{eq:kl_alignment} for $i\in\Omega(\mathbf X_b)$
        \State Set $k_b=\min(k,|\Omega(\mathbf X_b)|)$ and compute Eq.~\eqref{eqn:AT-k-term}
      \EndIf
    \EndFor
    \State Average $\mathcal L_{\mathrm{AT-}k}$ over frames with candidates; set it to zero if none exist
    \State $\mathcal L\gets\mathcal L_{\mathrm{sup}}+\gamma\mathcal L_{\mathrm{AT-}k}$
    \State $\bm\theta\gets\operatorname{OptimizerStep}(\bm\theta,\nabla_{\bm\theta}\mathcal L,\eta)$
  \EndFor
\EndFor
\end{algorithmic}
\end{algorithm}

\subsection{Theoretical Properties of the Alignment Objective}
\label{sec:theoretical-properties}
We next establish that the KL target is consistent with the epistemic uncertainty in Eq.~\eqref{eq:uncertainties}, and that the AT-$k$ formulation retains the same zero-loss solution as aligning every candidate cell. These properties concern the Dirichlet parameters and the vector of cell-wise discrepancies. They do not assert convexity of the neural network objective in $\bm\theta$.

\begin{proposition}[Consistency of the KL target and Dirichlet vacuity]
\label{prop:kl-vacuity}
Let $C\geq2$, $\bm e\in\mathbb R_+^C$, $\bm\alpha=\bm e+\mathbf1$, and
\begin{equation}
u^{\mathrm{epis}}(\bm\alpha)=\frac{C}{\alpha_0},
\qquad
d(\bm\alpha)=\mathrm{KL}\!\left(
\mathrm{Dir}(\bm\alpha)\,\|\,\mathrm{Dir}(\mathbf1)\right).
\end{equation}
For this target, the discrepancy has the explicit form
\begin{align}
d(\bm\alpha)
={}&\log\Gamma(\alpha_0)-\sum_{c=1}^{C}\log\Gamma(\alpha_c)
-\log\Gamma(C) \nonumber\\
&+\sum_{c=1}^{C}(\alpha_c-1)
\left[\psi(\alpha_c)-\psi(\alpha_0)\right].
\label{eq:dirichlet-kl-uniform}
\end{align}
Then $0<u^{\mathrm{epis}}\leq1$, $d\geq0$, and
\begin{equation}
d(\bm\alpha)=0
\quad\Longleftrightarrow\quad
u^{\mathrm{epis}}(\bm\alpha)=1
\quad\Longleftrightarrow\quad
\bm e=\mathbf0.
\label{eq:kl-vacuity-equivalence}
\end{equation}
Thus $\mathrm{Dir}(\mathbf1)$ is the unique zero-discrepancy target and the unique parameter value with maximum vacuity in the admissible EDL parameter space.
\end{proposition}

\begin{proof}
Because $\alpha_c=e_c+1$ and $e_c\geq0$,
$\alpha_0=C+\sum_{c=1}^{C}e_c\geq C$. Hence
$0<u^{\mathrm{epis}}=C/\alpha_0\leq1$. Equality
$u^{\mathrm{epis}}=1$ holds exactly when
$\sum_c e_c=0$. Nonnegativity of every $e_c$ then gives
$\bm e=\mathbf0$, or equivalently $\bm\alpha=\mathbf1$.

Let $q_{\bm\alpha}$ and $q_{\mathbf1}$ denote the densities of $\mathrm{Dir}(\bm\alpha)$ and $\mathrm{Dir}(\mathbf1)$, respectively. On the probability simplex,
\begin{equation}
q_{\bm\alpha}(\mathbf p)
=\frac{\Gamma(\alpha_0)}{\prod_{c=1}^{C}\Gamma(\alpha_c)}
\prod_{c=1}^{C}p_c^{\alpha_c-1},
\qquad q_{\mathbf1}(\mathbf p)=\Gamma(C).
\label{eq:dirichlet-densities}
\end{equation}
Using $\mathbb E_{q_{\bm\alpha}}[\log p_c]=\psi(\alpha_c)-\psi(\alpha_0)$ in
$d(\bm\alpha)=\mathbb E_{q_{\bm\alpha}}[\log q_{\bm\alpha}-\log q_{\mathbf1}]$ gives Eq.~\eqref{eq:dirichlet-kl-uniform}.

Gibbs' inequality gives $d(\bm\alpha)\geq0$, with equality exactly when the two Dirichlet densities are equal almost everywhere. The Dirichlet density on the interior of the probability simplex is proportional to
$\prod_{c=1}^{C}p_c^{\alpha_c-1}$. This density is constant, as is the density of $\mathrm{Dir}(\mathbf1)$, only when every exponent $\alpha_c-1$ is zero. Therefore $d(\bm\alpha)=0$ if and only if $\bm\alpha=\mathbf1$, which is equivalent to both $\bm e=\mathbf0$ and $u^{\mathrm{epis}}=1$.
\end{proof}

For a fixed frame with $m=|\Omega(\mathbf X)|>0$, write the candidate-cell discrepancies as $\mathbf d=(d_1,\ldots,d_m)\in\mathbb R_+^m$ and order them as $d_{[1]}\geq\cdots\geq d_{[m]}$. The next result gives the variational formulation of their average Top-$k'$ value. This form is useful for analyzing the objective even though direct Top-$k$ selection is used to evaluate Eq.~\eqref{eqn:AT-k-term} in our experiments.

\begin{theorem}[Average Top-$k$ representation and alignment consistency]
\label{thm:atk-representation}
For any integer $1\leq k'\leq m$, define
$A_{k'}(\mathbf d)=k'^{-1}\sum_{j=1}^{k'}d_{[j]}$. Then
\begin{align}
A_{k'}(\mathbf d)
&=\frac{1}{k'}\max_{\substack{\mathbf c\in[0,1]^m\\
\mathbf c^\top\mathbf1=k'}}\mathbf c^\top\mathbf d
\label{eq:atk-capped-simplex}\\
&=\min_{\lambda\geq0}\left\{
\lambda+\frac{1}{k'}\sum_{i=1}^{m}[d_i-\lambda]_+
\right\}.
\label{eq:atk-variational}
\end{align}
Moreover, $A_{k'}$ is convex in $\mathbf d$ and satisfies
\begin{equation}
\frac{1}{m}\sum_{i=1}^{m}d_i=A_m(\mathbf d)
\leq A_{k'}(\mathbf d)
\leq A_1(\mathbf d)=\max_i d_i.
\label{eq:atk-bounds}
\end{equation}
Let $\mathcal C_{k'}^*(\mathbf d)$ denote the set of maximizers in Eq.~\eqref{eq:atk-capped-simplex}. Its subdifferential is
\begin{equation}
\partial A_{k'}(\mathbf d)=
\left\{\frac{\mathbf c}{k'}:
\mathbf c\in\mathcal C_{k'}^*(\mathbf d)\right\}.
\label{eq:atk-subdifferential}
\end{equation}
For any $\mathbf d,\mathbf d'\in\mathbb R_+^m$, it also satisfies
\begin{align}
|A_{k'}(\mathbf d)-A_{k'}(\mathbf d')|
&\leq \frac{\|\mathbf d-\mathbf d'\|_1}{k'},\nonumber\\
|A_{k'}(\mathbf d)-A_{k'}(\mathbf d')|
&\leq \frac{\|\mathbf d-\mathbf d'\|_2}{\sqrt{k'}},\nonumber\\
|A_{k'}(\mathbf d)-A_{k'}(\mathbf d')|
&\leq \|\mathbf d-\mathbf d'\|_\infty.
\label{eq:atk-stability}
\end{align}
Finally, $A_{k'}(\mathbf d)=0$ if and only if $d_i=0$ for every $i\in\{1,\ldots,m\}$.
\end{theorem}

\begin{proof}
For any $\mathbf c\in[0,1]^m$ with
$\mathbf c^\top\mathbf1=k'$, the linear objective
$\mathbf c^\top\mathbf d$ is maximized by assigning unit
weight to the $k'$ largest entries of $\mathbf d$ and zero
weight to the others. Hence,
\[
A_{k'}(\mathbf d)
=
\frac{1}{k'}
\max_{\substack{\mathbf c\in[0,1]^m\\
\mathbf c^\top\mathbf1=k'}}
\mathbf c^\top\mathbf d,
\]
which proves Eq.~\eqref{eq:atk-capped-simplex}.

To obtain the variational form, consider the equivalent
minimization of $-\mathbf c^\top\mathbf d$ under
$\mathbf c^\top\mathbf1=k'$ and $0\leq\mathbf c\leq\mathbf1$.
Let $\rho\in\mathbb R$ be the multiplier for the equality
constraint and $\mathbf u,\mathbf v\geq\mathbf0$ those for the
lower and upper bounds. The Lagrangian is
\[
L(\mathbf c,\rho,\mathbf u,\mathbf v)
=
(-\mathbf d+\rho\mathbf1-\mathbf u+\mathbf v)^\top\mathbf c
-k'\rho-\mathbf v^\top\mathbf1.
\]
The infimum over $\mathbf c$ is finite iff
$-\mathbf d+\rho\mathbf1-\mathbf u+\mathbf v=\mathbf0$.
Since the primal is a feasible and bounded linear program,
strong duality holds. Eliminating $\mathbf u$ gives
\[
\sum_{j=1}^{k'}d_{[j]}
=
\min_{\substack{\rho\in\mathbb R,\ \mathbf v\geq\mathbf0\\
\rho\mathbf1+\mathbf v-\mathbf d\geq\mathbf0}}
\left(k'\rho+\mathbf v^\top\mathbf1\right).
\]
For fixed $\rho$, the smallest feasible component is
$v_i=[d_i-\rho]_+$, yielding
\[
\sum_{j=1}^{k'}d_{[j]}
=
\min_{\rho\in\mathbb R}
\left\{
k'\rho+\sum_{i=1}^{m}[d_i-\rho]_+
\right\}.
\]
Because $d_i\geq0$, an optimum is attained at
$\rho=d_{[k']}\geq0$, so the minimization may be restricted to
$\rho\geq0$. Dividing by $k'$ and setting $\lambda=\rho$
proves Eq.~\eqref{eq:atk-variational}; this is the standard
average Top-$k$ variational representation
\cite{Fan2017LearningWA}.

Equation~\eqref{eq:atk-capped-simplex} expresses $A_{k'}$ as
the support function of the capped simplex scaled by $1/k'$.
Hence, $A_{k'}$ is convex in $\mathbf d$, and its maximizing
coefficients give the subdifferential in
Eq.~\eqref{eq:atk-subdifferential}. When
$k'<m$ and $d_{[k']}>d_{[k'+1]}$, the maximizer is unique,
assigning gradient $1/k'$ to selected entries and zero otherwise;
ties yield the corresponding fractional allocations.

Every $\mathbf c/k'$ in the subdifferential satisfies
\[
\left\|\frac{\mathbf c}{k'}\right\|_\infty\leq\frac{1}{k'},
\qquad
\left\|\frac{\mathbf c}{k'}\right\|_2\leq\frac{1}{\sqrt{k'}},
\qquad
\left\|\frac{\mathbf c}{k'}\right\|_1=1,
\]
from $0\leq c_i\leq1$ and $\sum_i c_i=k'$. The corresponding
dual-norm inequalities give Eq.~\eqref{eq:atk-stability}.

Finally, for $1\leq k'<m$,
\[
A_{k'+1}
=
\frac{k'A_{k'}+d_{[k'+1]}}{k'+1}
\leq A_{k'},
\]
since $d_{[k'+1]}\leq A_{k'}$, yielding
Eq.~\eqref{eq:atk-bounds} by repetition. Since $d_i\geq0$,
$A_{k'}(\mathbf d)=0$ iff $d_i=0$ for all $i$.
\end{proof}

\begin{proposition}[Finite-loss distribution-alignment bound]
\label{prop:finite-alignment}
For a frame with $\Omega(\mathbf X)\neq\varnothing$, let
$\varepsilon=\mathcal L_{\mathrm{AT-}k}(\mathbf X;\bm\theta)$ and
$k_{\mathbf X}=\min(k,|\Omega(\mathbf X)|)$. Then every candidate cell satisfies
\begin{align}
d_i(\mathbf X)&\leq k_{\mathbf X}\varepsilon,
&&i\in\Omega(\mathbf X),\nonumber\\
\mathrm{TV}\!\left(
\mathrm{Dir}(\bm\alpha_i),\mathrm{Dir}(\mathbf1)
\right)
&\leq\sqrt{\frac{k_{\mathbf X}\varepsilon}{2}},
&&i\in\Omega(\mathbf X),
\label{eq:finite-alignment-bound}
\end{align}
where $\mathrm{TV}$ denotes total variation distance.
\end{proposition}

\begin{proof}
The largest candidate discrepancy is included in the Top-$k_{\mathbf X}$ sum. Therefore
$d_i\leq d_{[1]}\leq\sum_{j=1}^{k_{\mathbf X}}d_{[j]}=k_{\mathbf X}\varepsilon$ for every candidate cell. Pinsker's inequality applied to Eq.~\eqref{eq:kl_alignment} gives the total-variation bound.
\end{proof}

Combining Proposition~\ref{prop:kl-vacuity} with Theorem~\ref{thm:atk-representation}, for every nonempty candidate set,
\begin{equation}
\mathcal L_{\mathrm{AT-}k}(\mathbf X;\bm\theta)=0
\quad\Longleftrightarrow\quad
u_i^{\mathrm{epis}}(\mathbf X)=1,
\quad \forall i\in\Omega(\mathbf X).
\label{eq:atk-alignment-consistency}
\end{equation}
Thus selecting $k_{\mathbf X}<|\Omega(\mathbf X)|$ changes which discrepancies receive gradient at a given iterate but does not introduce a different zero-loss solution. Equation~\eqref{eq:atk-bounds} also places AT-$k$ between averaging all candidate discrepancies and using only their maximum. These results establish the internal consistency of the uncertainty-alignment objective; they do not assume that mapped camera-view uncertainty is a perfect semantic OOD mask or guarantee convergence of the nonconvex network training problem.

\section{Experimental settings}

\subsection{Datasets and Evaluation Protocol}
\feng{Following the settings of the recent work, UFCE~\cite{yu2024predictive}}, we evaluate on CARLA and NuScenes/NuImages using two OOD settings per dataset. In CARLA, deer, bear, and cow are pseudo-OOD objects present in the training split. Wolf and kangaroo define separate true-OOD test settings. Each CARLA true-OOD test set contains 2,000 frames collected across five towns. In NuScenes, bicycles and bicycle racks are pseudo-OOD objects present in training for the motorcycle test setting. Traffic cones and pushable/pullable objects are pseudo-OOD objects present in training for the barrier test setting. The NuScenes training split is divided 8:2 for training and validation, and its official validation split is used for testing.

Pseudo-OOD and true-OOD class annotations define the experimental splits. These annotations are not provided to CVUA as training inputs or training targets. The training splits contain pseudo-OOD samples. The BEV target remains vehicle versus background. Consequently, pseudo-OOD cells retain their ordinary background target in $\mathcal L_{\mathrm{sup}}$. Their mapped camera-view uncertainty can place them in $\Omega(\mathbf X)$ for $\mathcal L_{\mathrm{AT-}k}$. Neither loss receives OOD labels for the pseudo-OOD samples. The true-OOD classes do not overlap with the pseudo-OOD classes. Frames containing a true-OOD class are excluded from BEV training and from training the camera-view estimator. True-OOD annotations are used only to enforce this separation and to construct test masks. This protocol evaluates generalization to unseen OOD object classes. Because NuScenes lacks the pixel-level semantic labels required by the camera-view estimator, that estimator is trained on NuImages after the same true-OOD exclusion. 
\feng{The dataset-level $k$ and $\tau$ values in Table~\ref{table:training_configurations} are selected using pseudo-OOD validation samples only; the held-out true-OOD classes and their labels are never used for hyperparameter selection. The selected values are then shared across all five backbones.}
Only the GaussianLSS pooling window is selected on validation data. All settings and checkpoints are fixed before evaluation on the corresponding true-OOD test split.

All BEV models use a $200\times200$ grid covering a $100\times100$ m area centered on the ego vehicle. The binary BEV target contains vehicle (cars, buses, and trucks) and background classes. We report vehicle IoU for segmentation and AUPR and AUROC for OOD detection.

For the training-time uncertainty mapping, CARLA uses dense pixel-level depth from the simulator's depth camera. In NuScenes, we project LiDAR points into each camera and assign a high-uncertainty pixel the depth of its nearest projected point when that point is within four image pixels. This reconstructs the pixel-level depth samples required by the mapping.

\begin{table*}[!ht]
\caption{OOD detection and vehicle segmentation results on CARLA and NuScenes.}
\label{table:bev_space_ood_detection_results}
\centering
\scriptsize
\setlength{\tabcolsep}{3.0pt}
\renewcommand{\arraystretch}{0.95}
\textbf{(a) CARLA}\par\vspace{-0.5mm}
\begin{tabular}{@{}ll|ccc|ccc@{}}
\toprule
& & \multicolumn{3}{c|}{\textbf{Wolf (OOD)}} & \multicolumn{3}{c}{\textbf{Kangaroo (OOD)}}\\
\textbf{Backbone} & \textbf{Method} & \textbf{AUPR} & \textbf{AUROC} & \textbf{Vehicle IoU} & \textbf{AUPR} & \textbf{AUROC} & \textbf{Vehicle IoU}\\
\midrule
\multirow{6}{*}{LSS}
& Deep Ensemble & 0.0041 & 0.6007 & 0.2744 & 0.0022 & 0.6230 & 0.2743\\
& Energy & 0.0044 & 0.6220 & 0.2761 & 0.0031 & 0.6581 & 0.2891\\
& EDL & 0.0039 & 0.6226 & 0.2793 & 0.0027 & 0.6497 & 0.2924\\
& EDL-UFCE & 0.0047 & 0.6821 & 0.2758 & 0.0035 & 0.7102 & 0.2877\\
& CVUA w/o Top-$k$ & 0.0149 & 0.6736 & 0.2727 & 0.0123 & 0.6984 & 0.2719\\
& CVUA & \highlightresult{0.0697} & \highlightresult{0.7025} & 0.2726 & \highlightresult{0.0583} & \highlightresult{0.7211} & 0.2724\\
\midrule
\multirow{6}{*}{CVT}
& Deep Ensemble & 0.0027 & 0.7179 & 0.3016 & 0.0057 & 0.6925 & 0.2998\\
& Energy & 0.0030 & 0.8130 & 0.2944 & 0.0064 & 0.7494 & 0.2945\\
& EDL & 0.0023 & 0.6851 & 0.2912 & 0.0052 & 0.6807 & 0.2937\\
& EDL-UFCE & 0.0464 & 0.8706 & 0.2939 & 0.0511 & 0.8881 & 0.2844\\
& CVUA w/o Top-$k$ & 0.0247 & 0.8683 & 0.2937 & 0.0430 & 0.8790 & 0.2940\\
& CVUA & \highlightresult{0.0973} & \highlightresult{0.8918} & 0.2933 & \highlightresult{0.1226} & \highlightresult{0.8945} & 0.2946\\
\midrule
\multirow{6}{*}{CycleBEV}
& Deep Ensemble & 0.0024 & 0.6006 & 0.3529 & 0.0033 & 0.6125 & 0.3414\\
& Energy & 0.0039 & 0.6036 & 0.3519 & 0.0057 & 0.6901 & 0.3542\\
& EDL & 0.0033 & 0.6529 & 0.3596 & 0.0045 & 0.6644 & 0.3530\\
& EDL-UFCE & 0.0152 & 0.7591 & 0.3481 & 0.0215 & 0.7379 & 0.3405\\
& CVUA w/o Top-$k$ & 0.0082 & 0.7355 & 0.3543 & 0.0192 & 0.7300 & 0.3511\\
& CVUA & \highlightresult{0.0866} & \highlightresult{0.8327} & 0.3582 & \highlightresult{0.0908} & \highlightresult{0.8331} & 0.3563\\
\midrule
\multirow{6}{*}{SimpleBEV}
& Deep Ensemble & 0.0018 & 0.5979 & 0.3254 & 0.0024 & 0.6137 & 0.3242\\
& Energy & 0.0021 & 0.6803 & 0.3230 & 0.0048 & 0.6997 & 0.3230\\
& EDL & 0.0019 & 0.6598 & 0.3241 & 0.0030 & 0.6621 & 0.3238\\
& EDL-UFCE & 0.0122 & 0.6910 & 0.3233 & 0.0101 & 0.7018 & 0.3241\\
& CVUA w/o Top-$k$ & 0.0032 & 0.6915 & 0.3234 & 0.0054 & 0.7013 & 0.3232\\
& CVUA & \highlightresult{0.1312} & \highlightresult{0.8528} & 0.3193 & \highlightresult{0.1579} & \highlightresult{0.8784} & 0.3233\\
\midrule
\multirow{6}{*}{GaussianLSS}
& Deep Ensemble & 0.0032 & 0.6118 & 0.3254 & 0.0026 & 0.6328 & 0.3410\\
& Energy & 0.0031 & 0.5825 & 0.3278 & 0.0023 & 0.6040 & 0.3359\\
& EDL & 0.0041 & 0.6841 & 0.3237 & 0.0030 & 0.6774 & 0.3360\\
& EDL-UFCE & 0.0039 & 0.6807 & 0.3320 & 0.0029 & 0.6758 & 0.3405\\
& CVUA w/o Top-$k$ & 0.0061 & 0.7186 & 0.3099 & 0.0051 & 0.7124 & 0.3215\\
& CVUA & \highlightresult{0.0629} & \highlightresult{0.8055} & 0.3250 & \highlightresult{0.0580} & \highlightresult{0.8183} & 0.3347\\
\bottomrule
\end{tabular}

\vspace{2.5mm}
\textbf{(b) NuScenes}\par\vspace{-0.5mm}
\begin{tabular}{@{}ll|ccc|ccc@{}}
\toprule
& & \multicolumn{3}{c|}{\textbf{Barrier (OOD)}} & \multicolumn{3}{c}{\textbf{Motorcycle (OOD)}}\\
\textbf{Backbone} & \textbf{Method} & \textbf{AUPR} & \textbf{AUROC} & \textbf{Vehicle IoU} & \textbf{AUPR} & \textbf{AUROC} & \textbf{Vehicle IoU}\\
\midrule
\multirow{6}{*}{LSS}
& Deep Ensemble & 0.0027 & 0.5424 & 0.2493 & 0.0008 & 0.6001 & 0.2538\\
& Energy & 0.0031 & 0.6343 & 0.2475 & 0.0009 & 0.6771 & 0.2501\\
& EDL & 0.0044 & 0.5818 & 0.2455 & 0.0008 & 0.6172 & 0.2496\\
& EDL-UFCE & 0.0027 & 0.4530 & 0.2601 & 0.0005 & 0.4765 & 0.2623\\
& CVUA w/o Top-$k$ & 0.0038 & 0.5916 & 0.2861 & 0.0043 & 0.7251 & 0.2831\\
& CVUA & \highlightresult{0.0554} & \highlightresult{0.7039} & 0.2757 & \highlightresult{0.1269} & \highlightresult{0.8555} & 0.2830\\
\midrule
\multirow{6}{*}{CVT}
& Deep Ensemble & 0.0042 & 0.6595 & 0.2501 & 0.0012 & 0.7797 & 0.2490\\
& Energy & 0.0035 & 0.6474 & 0.2456 & 0.0009 & 0.7732 & 0.2456\\
& EDL & 0.0040 & 0.6756 & 0.2529 & 0.0010 & 0.7866 & 0.2499\\
& EDL-UFCE & 0.0042 & 0.7099 & 0.2520 & 0.0011 & 0.8117 & 0.2487\\
& CVUA w/o Top-$k$ & 0.0069 & 0.7557 & 0.2651 & 0.0028 & 0.8536 & 0.2598\\
& CVUA & \highlightresult{0.0396} & \highlightresult{0.8210} & 0.2679 & \highlightresult{0.0559} & \highlightresult{0.8715} & 0.2623\\
\midrule
\multirow{6}{*}{CycleBEV}
& Deep Ensemble & 0.0031 & 0.5813 & 0.2628 & 0.0011 & 0.7212 & 0.2630\\
& Energy & 0.0035 & 0.6017 & 0.2620 & 0.0010 & 0.6696 & 0.2649\\
& EDL & 0.0039 & 0.5638 & 0.2712 & 0.0010 & 0.6521 & 0.2694\\
& EDL-UFCE & 0.0055 & 0.6185 & 0.2715 & 0.0009 & 0.6988 & 0.2715\\
& CVUA w/o Top-$k$ & 0.0049 & 0.6611 & 0.2694 & 0.0044 & 0.8141 & 0.2709\\
& CVUA & \highlightresult{0.0449} & \highlightresult{0.8094} & 0.2715 & \highlightresult{0.0644} & \highlightresult{0.8641} & 0.2727\\
\midrule
\multirow{6}{*}{SimpleBEV}
& Deep Ensemble & 0.0040 & 0.6384 & 0.2730 & 0.0008 & 0.7200 & 0.2754\\
& Energy & 0.0035 & 0.6309 & 0.2714 & 0.0008 & 0.7035 & 0.2763\\
& EDL & 0.0026 & 0.4906 & 0.2739 & 0.0006 & 0.5570 & 0.2792\\
& EDL-UFCE & 0.0023 & 0.4631 & 0.2658 & 0.0006 & 0.4952 & 0.2755\\
& CVUA w/o Top-$k$ & 0.0058 & 0.6162 & 0.2975 & 0.0026 & 0.7414 & 0.2992\\
& CVUA & \highlightresult{0.0283} & \highlightresult{0.7734} & 0.2962 & \highlightresult{0.0415} & \highlightresult{0.8505} & 0.2623\\
\midrule
\multirow{6}{*}{GaussianLSS}
& Deep Ensemble & 0.0045 & 0.6801 & 0.3017& 0.0013 & 0.7599 & 0.3044\\
& Energy & 0.0042 & 0.6953 & 0.2988 & 0.0010 & 0.7524 & 0.2995\\
& EDL & 0.0054 & 0.6303 & 0.3044 & 0.0014 & 0.7111 & 0.2999\\
& EDL-UFCE & 0.0039 & 0.5555 & 0.3070 & 0.0010 & 0.6669 & 0.3051\\
& CVUA w/o Top-$k$ & 0.0051 & 0.6638 & 0.3081 & 0.0045 & 0.8178 & 0.3010\\
& CVUA & \highlightresult{0.0251} & \highlightresult{0.7143} & 0.3047 & \highlightresult{0.1340} & \highlightresult{0.8150} & 0.3049\\
\bottomrule
\end{tabular}
\end{table*}

\begin{table}[!htbp]
\caption{CVUA training configurations. All runs use 40 epochs, $\beta=10^{-3}$, and $\gamma=10^{-2}$.}
\label{table:training_configurations}
\centering
\footnotesize
\setlength{\tabcolsep}{3pt}
\begin{tabular}{@{}lccc@{}}
\toprule
\textbf{Backbone} & \textbf{Optimizer} & \textbf{Batch size} & \textbf{Learning rate}\\
\midrule
\multicolumn{4}{c}{\textbf{CARLA: $k=800$, $\tau=0.90$}}\\
LSS & Adam & 16 & $10^{-3}$\\
CVT & Adam & 8 & $10^{-3}$\\
CycleBEV & Adam & 8 & $10^{-3}$\\
SimpleBEV & AdamW & 4 & $3\times10^{-4}$\\
GaussianLSS & Adam & 4 & $3\times10^{-4}$\\
\midrule
\multicolumn{4}{c}{\textbf{NuScenes: $k=50$, $\tau=0.50$}}\\
LSS & Adam & 32 & $10^{-2}$\\
CVT & Adam & 8 & $10^{-3}$\\
CycleBEV & Adam & 8 & $10^{-3}$\\
SimpleBEV & AdamW & 4 & $3\times10^{-4}$\\
GaussianLSS & AdamW & 4 & $3\times10^{-4}$\\
\bottomrule
\end{tabular}
\vspace{-2mm}
\end{table}

\subsection{Models and Implementation}
\feng{We evaluate five recent BEV models: CycleBEV~\cite{hong2026cyclebev}, GaussianLSS~\cite{Lu_2025_CVPR}, SimpleBEV~\cite{harley2023simple},  CVT~\cite{zhou2022cross}, and  LSS~\cite{Philion2020LiftSS}}, with deep ensembles~\cite{NIPS2017_9ef2ed4b}, energy scores~\cite{NEURIPS2020_f5496252}, EDL~\cite{NEURIPS2018_a981f2b7}, and EDL-UFCE~\cite{yu2024predictive}. Deep ensembles use three independently trained models. For GaussianLSS, we retain its multi-task segmentation, center, and offset losses~\cite{Lu_2025_CVPR} and replace the vehicle head with the two-class evidential output. Its CVUA score uses a validation-selected local max-pooling window of $5\times5$ on CARLA and $3\times3$ on NuScenes.

All models train for 40 epochs using the configurations in Table~\ref{table:training_configurations}. The released CVUA configurations use negative-entropy weight $\beta=10^{-3}$ and alignment weight $\gamma=10^{-2}$. Vehicle/background class weights are $[2.0,1.0]$, except $[2.13,1.0]$ for SimpleBEV. The auxiliary camera-view estimator is DeepLabv3+ with a ResNet101 backbone~\cite{chen2018encoderdecoderatrousseparableconvolution}; it predicts background, vehicle, and drivable-area classes with weights $[1.0,2.0,1.0]$. All BEV backbones for a dataset use uncertainty maps exported from the same camera model.

\section{Experimental Results}

\subsection{BEV OOD Detection}

Table~\ref{table:bev_space_ood_detection_results} reports both OOD test settings separately for CARLA and NuScenes. Because OOD cells constitute only a small fraction of the BEV grid, AUPR is particularly stringent in this setting and can remain low even when AUROC is moderate. CVUA consistently outperforms the non-CVUA baselines in AUPR and AUROC across all evaluated dataset--backbone--OOD combinations. Relative to the strongest non-CVUA baseline in each combination, the AUPR gains range from $0.0509$ to $0.1478$ on CARLA and from $0.0197$ to $0.1326$ on NuScenes. The corresponding AUROC gains range from $0.0064$ to $0.1766$ and from $0.0190$ to $0.1909$, respectively.

The improvements are consistent across substantially different camera-to-BEV mechanisms. On CARLA, CVUA improves AUPR over the strongest non-CVUA baseline by $0.0650$/$0.0526$ for LSS, $0.0509$/$0.0715$ for CVT, $0.0714$/$0.0693$ for CycleBEV, $0.1190$/$0.1478$ for SimpleBEV, and $0.0588$/$0.0550$ for GaussianLSS on the Wolf/Kangaroo settings, respectively. This consistency indicates that the benefit is not tied to a particular view-transformation mechanism, spanning depth lifting, cross-view attention, cycle-consistent transformation, coordinate-based sampling, and Gaussian splatting.

The same trend holds on the real-world NuScenes benchmark. For example, CVUA improves AUROC by $0.1909$ over the strongest non-CVUA baseline for CycleBEV under Barrier OOD and improves AUPR by $0.1326$ for GaussianLSS under Motorcycle OOD. SimpleBEV also shows substantial gains: CVUA improves AUPR/AUROC by $0.0243/0.1350$ for Barrier OOD and by $0.0407/0.1305$ for Motorcycle OOD relative to the strongest non-CVUA baselines. Notably, CVUA also improves OOD discrimination with GaussianLSS, which explicitly models depth uncertainty during view transformation, suggesting that predictive cross-view uncertainty alignment provides complementary information beyond uncertainty-aware geometric representation.

The comparison with CVUA without Top-$k$ isolates the effect of focused alignment. Top-$k$ substantially improves AUPR across all evaluated combinations and improves AUROC in all but one setting; for GaussianLSS under Motorcycle OOD, AUROC changes slightly from $0.8178$ to $0.8150$ while AUPR increases markedly from $0.0045$ to $0.1340$. Relative to CVUA without Top-$k$, vehicle IoU changes by at most $0.0369$. Overall, the large OOD-detection improvements occur without a corresponding collapse in vehicle segmentation performance, indicating that CVUA primarily improves uncertainty discrimination rather than trading ID segmentation accuracy for higher OOD scores.

Figure~\ref{fig:ood_grid_comparison} provides qualitative examples. CVUA assigns high epistemic uncertainty to the ground-truth OOD regions while producing more spatially concentrated responses than EDL and EDL-UFCE in these scenes. In contrast, EDL and EDL-UFCE exhibit more diffuse responses in surrounding ID regions, while the energy score misses portions of the displayed OOD regions. These qualitative patterns are consistent with the AUPR and AUROC improvements in Table~\ref{table:bev_space_ood_detection_results}.

\begin{table}[!htbp]
\caption{Camera-view cue ablations. Label source: CARLA/LSS. Pixel removal: SimpleBEV on CARLA--Wolf and NuScenes--Motorcycle.}
\label{table:camera_uncertainty_cues}
\centering
\footnotesize
\textbf{Camera label source (CARLA, LSS)}\\[1mm]
\begin{tabular}{@{}lcc@{}}
\toprule
\textbf{Source} & \textbf{AUPR} & \textbf{AUROC}\\
\midrule
Predicted & 0.05205 & 0.6559\\
Ground truth & 0.06200 & 0.7589\\
\bottomrule
\end{tabular}

\vspace{1.5mm}
\textbf{Camera-view estimator}\\[1mm]
\setlength{\tabcolsep}{2.5pt}
\begin{tabular}{@{}lcccc@{}}
\toprule
\textbf{Dataset} & \textbf{OOD AUPR} & \textbf{OOD AUROC} & \textbf{OOD IoU} & \textbf{Vehicle IoU}\\
\midrule
CARLA & 0.63 & 0.99 & 0.44 & 0.91\\
NuImages & 0.74 & 0.99 & 0.39 & 0.84\\
\bottomrule
\end{tabular}

\vspace{1.5mm}
\textbf{Random camera-uncertainty pixel removal (SimpleBEV)}\\[1mm]
\setlength{\tabcolsep}{3pt}
\begin{tabular}{@{}c|cc|cc@{}}
\toprule
& \multicolumn{2}{c|}{\textbf{CARLA}} & \multicolumn{2}{c}{\textbf{NuScenes}}\\
\textbf{Removed} & \textbf{AUPR} & \textbf{AUROC} & \textbf{AUPR} & \textbf{AUROC}\\
\midrule
$0\%$ & 0.1312 & 0.8528 & 0.1340 & 0.8150\\
$10\%$ & 0.1310 & 0.8515 & 0.1337 & 0.8174\\
$20\%$ & 0.1328 & 0.8590 & 0.1275 & 0.8046\\
$30\%$ & 0.1292 & 0.8482 & 0.1288 & 0.8073\\
$40\%$ & 0.1309 & 0.8411 & 0.1293 & 0.7998\\
$50\%$ & 0.1280 & 0.8401 & 0.1272 & 0.7984\\
\bottomrule
\end{tabular}
\vspace{-2mm}
\end{table}

\subsection{Ablations}

\noindent \textbf{Effect of Top-$k$ alignment.}
The Top-$k$ comparisons in Table~\ref{table:bev_space_ood_detection_results} show that uncertainty transfer alone is insufficient: CVUA without Top-$k$ generally provides substantially smaller gains, whereas focused alignment consistently improves both OOD metrics. The camera-to-BEV reconstruction has vehicle IoU $0.4796$ and thresholded OOD IoU $0.2432$, confirming that mapped regions are imperfect. These results support the motivation for selecting the largest alignment discrepancies rather than treating every mapped cell as an equally reliable target.

\begin{table}[!htbp]
\caption{Sensitivity to Top-$k$ and training-time expansion of mapped high-uncertainty regions. Test masks are unchanged.}
\label{table:mapping_sensitivity}
\centering
\footnotesize
\textbf{Top-$k$ sensitivity (NuScenes Barrier, LSS)}\\[1mm]
\begin{tabular}{@{}ccc@{}}
\toprule
\textbf{$k$} & \textbf{AUPR} & \textbf{AUROC}\\
\midrule
60 & 0.0560 & 0.7199\\
55 & 0.0562 & 0.7210\\
50 & 0.0554 & 0.7039\\
45 & 0.0552 & 0.7035\\
40 & 0.0561 & 0.7062\\
\bottomrule
\end{tabular}

\vspace{1.5mm}
\textbf{Sensitivity to synthetic expansion of mapped high-uncertainty regions}\\[1mm]
\setlength{\tabcolsep}{2pt}
\begin{tabular}{@{}cc|cc|cc@{}}
\toprule
\textbf{Dataset} & \textbf{Expansion} & \multicolumn{2}{c|}{\textbf{LSS}} & \multicolumn{2}{c}{\textbf{SimpleBEV}}\\
& \textbf{(cells)} & \textbf{AUPR} & \textbf{AUROC} & \textbf{AUPR} & \textbf{AUROC}\\
\midrule
\multirow{4}{*}{CARLA} & 2 & 0.0618 & 0.6537 & 0.1511 & 0.8640\\
& 4 & 0.0594 & 0.6393 & 0.1495 & 0.8258\\
& 8 & 0.0557 & 0.6210 & 0.1450 & 0.8281\\
& 16 & 0.0452 & 0.6116 & 0.1313 & 0.7959\\
\midrule
\multirow{4}{*}{NuScenes} & 2 & 0.1160 & 0.8766 & 0.2622 & 0.9175\\
& 4 & 0.1055 & 0.8445 & 0.2645 & 0.9087\\
& 8 & 0.1052 & 0.8399 & 0.2219 & 0.8799\\
& 16 & 0.0842 & 0.7590 & 0.1953 & 0.7185\\
\bottomrule
\end{tabular}
\vspace{-2mm}
\end{table}

\noindent \textbf{Robustness to camera-view uncertainty cues.}
Table~\ref{table:camera_uncertainty_cues} evaluates dependence on the quality of the camera-view signal. Replacing predicted camera labels with ground-truth labels in the CARLA/LSS controlled experiment improves AUPR from $0.05205$ to $0.06200$ and AUROC from $0.6559$ to $0.7589$, showing that more accurate camera-space information can further improve alignment while predicted cues remain effective. More importantly, randomly removing up to $50\%$ of the camera-view uncertainty pixels causes only moderate degradation: on CARLA, AUPR/AUROC change from $0.1312/0.8528$ to $0.1280/0.8401$, and on NuScenes from $0.1340/0.8150$ to $0.1272/0.7984$. Thus, CVUA does not require perfectly dense camera-view uncertainty maps. The camera-view estimator itself reaches AUROC $0.99$ on both camera-view datasets, providing reliable cues for downstream alignment.

\vspace{1mm}
\noindent \textbf{Sensitivity to alignment and mapping quality.}
Table~\ref{table:mapping_sensitivity} further evaluates robustness to the Top-$k$ parameter and geometric mapping errors. Varying $k$ from $40$ to $60$ changes AUPR by only $0.0010$ and AUROC by $0.0175$ in the NuScenes Barrier/LSS setting, indicating limited sensitivity around the selected value. We additionally expand the mapped high-uncertainty regions by up to $16$ BEV cells while keeping the held-out test masks unchanged. Performance generally degrades as the expansion becomes more severe, as expected, but remains competitive under moderate perturbations. Together, these experiments indicate that CVUA is robust to both uncertainty-cue sparsity and imperfect camera-to-BEV localization.

\section{Conclusion and Future Work}
We propose CVUA to explicitly model and align uncertainty throughout the camera-to-BEV transformation. The framework transfers camera-view uncertainty into BEV space through geometry-aware mapping and aligns it with BEV uncertainty using Top-$k$ regularization. Results across five BEV backbones on CARLA and NuScenes demonstrate consistent improvements in OOD detection while preserving comparable segmentation accuracy. Because the camera-view uncertainty estimator and mapping modules are used only during training, CVUA introduces no additional inference-time modules. Future work will investigate uncertainty alignment under uncertain geometry and dynamic driving environments.

\bibliographystyle{IEEEtran}
\bibliography{reference}
\end{document}